\documentclass[letterpaper]{article} 
\usepackage[preprint]{aaai2027}
\usepackage[hyphens]{url}  
\usepackage{graphicx} 
\usepackage{natbib}  
\usepackage{caption} 
\usepackage{booktabs}
\usepackage{amsmath}
\usepackage{amssymb}
\usepackage{algorithm}
\usepackage{algorithmic}

\newcommand{\venuetag}[1]{{\tiny\textcolor{gray}{#1}}}
\newcommand{\up}{$\uparrow$}
\newcommand{\dn}{$\downarrow$}

\title{TRACE: \underline{Tra}cking Intra- and Inter-\underline{C}hunk \underline{E}volution\\
  via Action-to-Action Attention for VLA Failure Detection}
\author{Mingxiang Shen, Tianhao Lyu, Yutong Fu, Yuting Chen, Qingchen Li,\\
  Guanglei Ding, Jiajia Chen, Yijia Zhang\thanks{Corresponding authors.},
  Guanghui He, Ningyi Xu\footnotemark[1]}
\affiliations{}

\begin{document}

\maketitle

\begin{abstract}
Vision-language-action (VLA) policies enable language-conditioned robotic manipulation, yet
may still fail silently during closed-loop execution, where mis-grasps, stagnation, or
collisions lead to unpredictable consequences and call for reliable online failure detection.
Existing detectors commonly rely on external vision-language models, repeated action sampling,
or compact policy-internal representations; the former two incur substantial overhead, while
the latter discard the dependencies among future actions within each chunk. We show that
these dependencies are directly exposed by action-to-action attention in the VLA action
expert, and that their evolution provides a signal of execution health: successful rollouts
exhibit regular, progress-tracking dynamics, whereas failures are often preceded by stalled,
oscillatory, or dispersed patterns. Based on this observation, we propose
TRACE (\textbf{Tra}cking Intra- and Inter-\textbf{C}hunk \textbf{E}volution), a lightweight
online detector that extracts relational information within each action chunk and causally
models its temporal evolution across successive replanning steps. TRACE reuses attention maps
from a single policy forward pass, requiring neither external VLMs nor repeated sampling.
Across $\pi_0$, $\pi_{0.5}$, and RhinoVLA on LIBERO and real-world tasks, TRACE achieves the
strongest overall accuracy and timeliness among all compared detectors and generalizes to
unseen tasks, with negligible inference-latency overhead.
Code and demos are available at
\ifdefined\pdfstartlink
  \pdfstartlink attr {/Border [0 0 0]} user {/Subtype /Link /A << /S /URI /URI (https://tdsmike.github.io/TRACE/) >>}%
\fi
\mbox{\url{https://tdsmike.github.io/TRACE/}}%
\ifdefined\pdfendlink\pdfendlink\fi.
\end{abstract}

\section{Introduction}
\label{sec:intro}

\begin{figure}[t]
\centering
\includegraphics[width=\columnwidth]{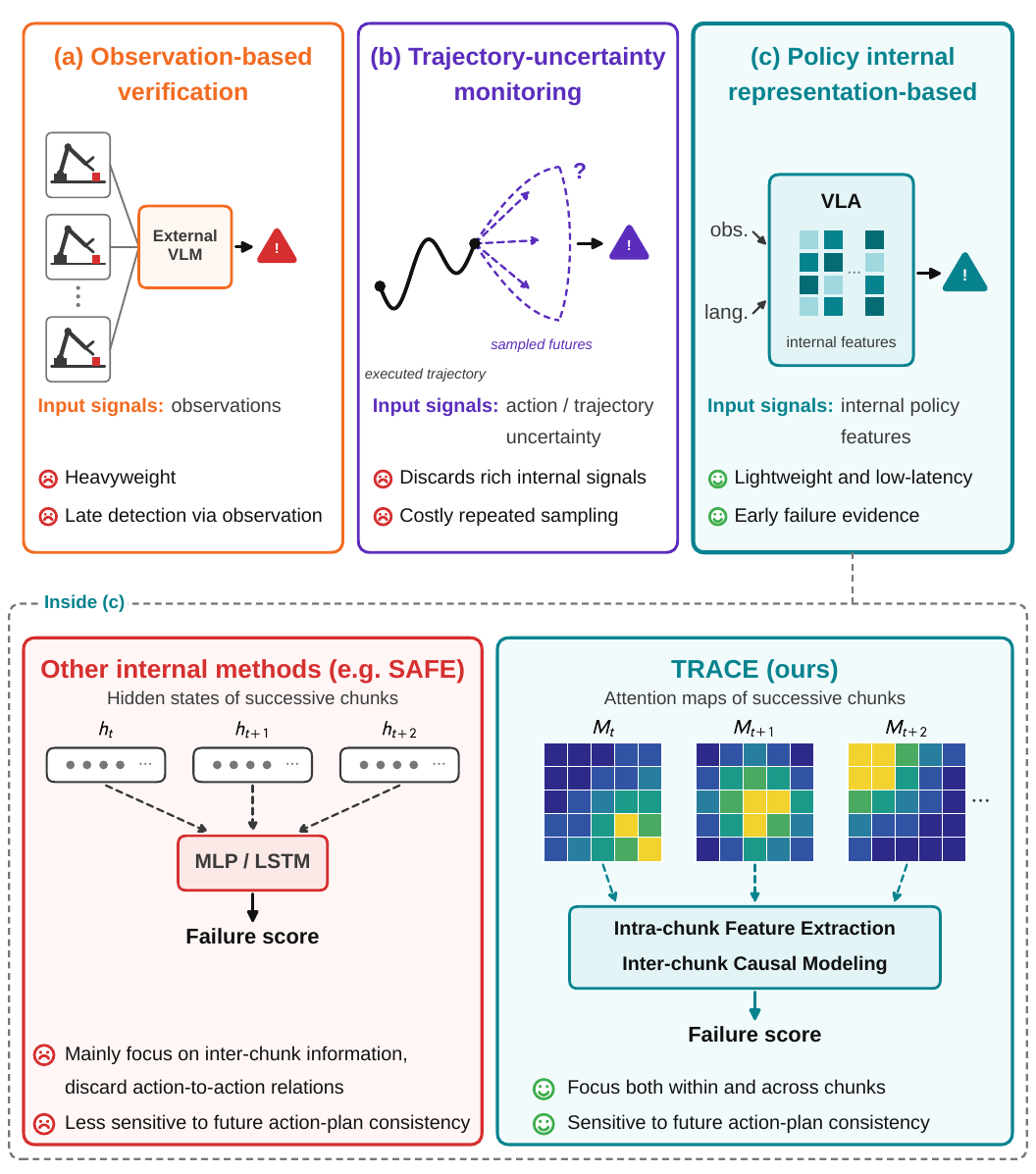}
\caption{Comparison of VLA failure-detection paradigms. External verification
(a) is heavyweight and late; uncertainty monitoring (b) needs costly repeated
sampling; internal methods (c) are lightweight and early. Within (c), prior
detectors compress each chunk into a 1D vector, whereas TRACE tracks 2D
action-to-action attention maps across chunks.}
\label{fig:paradigms}
\end{figure}

Vision-language-action (VLA) models map camera observations, robot state, and a natural-language
instruction to robot actions, and have become a practical interface for
language-conditioned manipulation~\cite{zitkovich2023rt2,kim2024openvla,ghosh2024octo}. Within
this family, flow-matching-based policies, represented by the $\pi_0$ and $\pi_{0.5}$
series~\cite{black2024pi0,black2025pi05}, have achieved strong performance and become a
mainstream VLA architecture, owing in part to their ability to model continuous, multimodal
action distributions: starting from a sequence of random noise, the policy integrates a
learned velocity field---the flow-matching process---to generate an action chunk, a short
sequence of future actions that the robot executes before the next policy query.

Although existing VLA models possess a certain degree of generalization, they may still fail to
complete tasks during closed-loop execution because of mis-grasping, stagnation, or
collisions~\cite{agia2024stac,liu2023reflect}. Moreover, after a failure occurs, standard VLA
policies often lack the ability to perceive it: with no explicit error signal, the policy may
fall into repeated attempts or other abnormal behaviors, leading to unpredictable
consequences~\cite{gu2025safe,zheng2026failingforward}. A detector that can promptly determine
whether a VLA policy has entered a failure state during execution is therefore essential for
deployment.

Existing VLA failure-detection methods follow three main paradigms
(Figure~\ref{fig:paradigms}). \emph{Observation-based
verification} uses an external vision-language model (VLM), separate from the VLA policy, to judge a rollout from rendered
frames~\cite{du2023successvqa,liu2023reflect,duan2024aha}, but incurs substantial computation and
GPU-memory overhead and typically reacts only after a failure becomes visually apparent.
\emph{Trajectory-uncertainty monitoring} estimates failure risk from uncertainty or inconsistency
in predicted actions and trajectories~\cite{agia2024stac,romer2025fiper}. Some methods require
repeated action sampling, while others rely only on output-level trajectory signals and leave the
VLA's rich internal features unused. \emph{Policy internal representation-based detection} combines low overhead
with timely detection: it assesses latent features produced during the VLA's normal forward
pass, as in SAFE, TDQC, and
Hide-and-Seek~\cite{gu2025safe,francismeretzki2026tdqc,park2026hideandseek}.

However, most existing internal-feature detectors focus on temporal relationships across action
chunks. They typically extract hidden states from the policy at successive control steps and model
their temporal evolution to identify abnormal execution. Such methods capture inter-action-chunk
dynamics but seldom consider intra-chunk structure, and thus leave the relationships among
future actions within each chunk less explicit. We
therefore seek to model temporal evolution while also preserving intra-action-chunk action-to-action
relationships. To obtain these relationships, we turn to action-to-action attention maps. They are
readily available from the policy's normal forward pass, and attention weights directly quantify
information exchange and dependencies among action tokens, making them a natural representation
of the relational structure within an action chunk.

We find that successful and failed rollouts exhibit clearly different attention dynamics.
During successful execution, the attention maps evolve in a stable, regular manner as the task
progresses. Failed rollouts, by contrast, often exhibit abnormal
dynamics, such as stalled attention patterns, oscillation, and diffusion. These anomalies often
emerge before the terminal failure becomes observable.
We therefore use the temporal evolution of action-to-action attention as a direct internal signal
for assessing the execution state of a VLA rollout.

To exploit this signal, we propose TRACE (Tracking Intra- and Inter-Chunk Evolution),
a lightweight relation-aware temporal failure detector composed of two components. First, a
feature extractor captures action-to-action correlations from each
attention map, modeling the dependencies \textbf{within} an action chunk. A causal
temporal model then processes these features \textbf{across} consecutive control steps to
capture the dynamics between action chunks and predict failure risk online using only
current and past information.

Based on this architecture, we build an online failure-detection system that runs
alongside the VLA policy with low overhead. Systematic experiments in simulation and
on a real-robot platform, covering $\pi_0$, $\pi_{0.5}$, and RhinoVLA with a Qwen3-VL
backbone~\cite{zhang2026rhinovla}, show that TRACE has a better overall performance than the baselines on
AUC, bACC, and TWA and remains effective across policy architectures and deployment
settings.

Our contributions are:
\begin{itemize}
  \item We analyze action-to-action attention in the action expert of flow-matching-based VLAs
  and reveal a strong association between its temporal evolution and rollout failures.
  \item We propose TRACE, a lightweight causal detector that learns failure-relevant intra- and
  inter-chunk dynamics from action-to-action attention map sequences and
  achieves the best overall performance in both simulation and real-robot experiments.
  \item We integrate TRACE into a VLA closed-loop control system for online
  failure detection and measure its effect on closed-loop action throughput.
\end{itemize}

\section{Related Work}
\label{sec:related}

\paragraph{Vision-Language-Action Policies.}
VLA policies map multimodal observations and language instructions to robot
actions~\cite{zitkovich2023rt2,kim2024openvla,ghosh2024octo}. Flow-matching policies such as
$\pi_0$ and $\pi_{0.5}$ generate continuous action chunks by integrating a learned velocity
field and currently define the state of the art in generalist
manipulation~\cite{black2024pi0,black2025pi05}. Our work assumes a fixed, pretrained
flow-matching VLA and studies online failure detection during its deployment.

\paragraph{Failure Detection for Vision-Language-Action Models.}
Existing VLA failure detection methods can be broadly categorized into three groups:
observation-based verification, trajectory-uncertainty monitoring, and policy internal
representation-based detection.

Observation-based verification methods use external perception or reasoning models to assess
task success. Representative works include SuccessVQA~\cite{du2023successvqa},
REFLECT~\cite{liu2023reflect}, AHA~\cite{duan2024aha},
Code-as-Monitor~\cite{zhou2025codeasmonitor}, I-FailSense~\cite{grislain2026ifailsense}, and
Robometer~\cite{liang2026robometer}, which leverage VLMs, LLMs, or geometric constraints for
failure detection and task-success prediction. Such methods rely on additional
visual-model inference and thus incur non-negligible overhead.

Trajectory-uncertainty monitoring methods estimate policy reliability from uncertainty or
inconsistency in predicted actions and trajectories. Existing approaches include methods such as
STAC~\cite{agia2024stac} and FIPER~\cite{romer2025fiper}. Some require repeated action sampling,
whereas others monitor only output-level trajectory signals, leaving the VLA's rich internal
features unused.

Policy internal representation-based detection methods exploit latent features from VLA models
for lightweight online monitoring. Representation-based metrics such as Mahalanobis
distance~\cite{lee2018mahalanobis} and cosine $k$-NN~\cite{gu2025safe}, as well as learned
detectors including FAIL-Detect~\cite{xu2025faildetect}, SAFE~\cite{gu2025safe}, and
TDQC~\cite{francismeretzki2026tdqc}, together with Hide-and-Seek~\cite{park2026hideandseek},
demonstrate that internal policy representations encode information relevant to failure
detection. However, these methods typically compress policy states or action sequences into
compact representations and do not explicitly model the structured interactions among action
tokens within predicted action chunks. In contrast, our method preserves the action expert's action-to-action attention as the
intra-chunk structure and tracks its evolution across chunks.

\begin{figure}[t]
\centering
\includegraphics[width=\columnwidth]{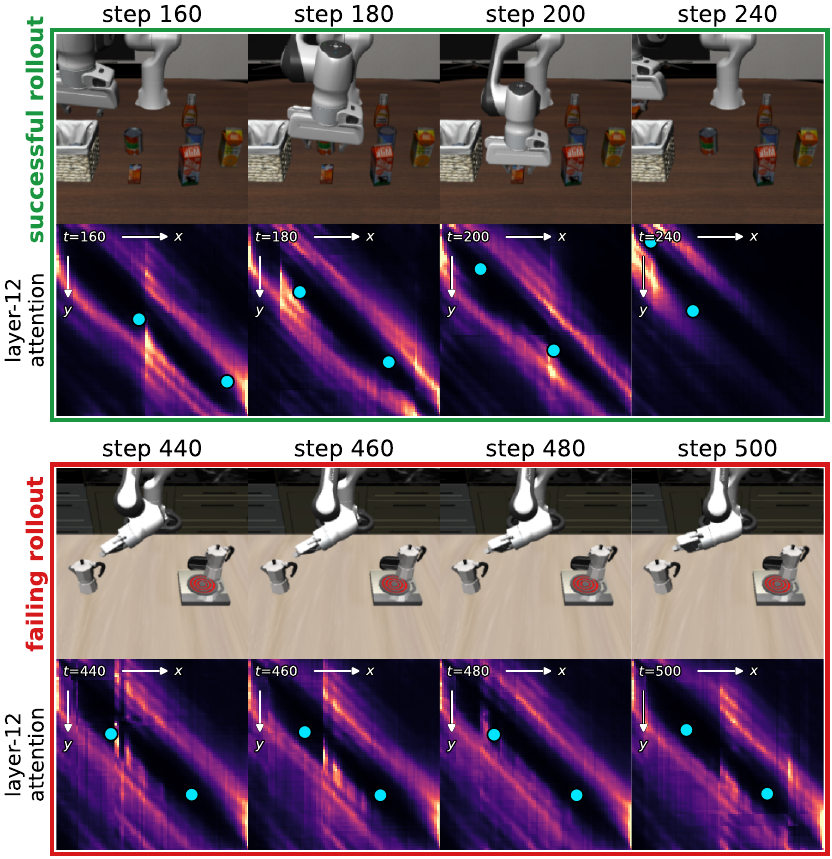}
\caption{Layer-12 action-to-action attention during a successful rollout (top) and a failing
rollout (bottom). Each step pairs the simulator frame with the head-averaged attention map
(query actions as rows, key actions as columns). Blue dots mark the mass centers of the
clustered attention.}
\label{fig:attn-time}
\end{figure}
\FloatBarrier

\section{Insight: Attention Drift as a Failure Signal}
\label{sec:insight}

Attention maps have long been read as a window into how transformer models organize their
computation~\cite{clark2019bert,olsson2022induction,xiao2024attentionsink}. In a flow-matching
VLA, it is natural to turn to the action expert's action-to-action attention: each entry
quantifies how strongly one action token attends to another, so the map reveals the information
exchange during chunk generation and reflects the policy's short-horizon organization of
upcoming actions within the chunk. This is the structure that compact hidden-state summaries
discard, and our ablation confirms its value: replacing the maps with pooled hidden states
degrades detection on all three metrics (Section~\ref{sec:ablation}). We examine how these
maps evolve as the rollout proceeds.

In Figure~\ref{fig:attn-time}, below each frame is the layer-12 attention map captured at
that replanning step (the layer choice is analyzed in Section~\ref{sec:ablation}). Entry
$(i,j)$ is the attention between the actions planned for steps $t{+}i$ and $t{+}j$: the
brighter the entry, the more tightly the policy couples the two future actions, and bright
regions typically gather actions serving the same upcoming moment, e.g., the steps around a
grasp.

To track how this structure evolves, we mark the mass center of each map with a blue dot.
Since the origin of each map is the current time step, the same action--action entry shifts
toward the upper left as execution steps forward. In successful rollouts, the dots indeed move steadily toward the
origin (Figure~\ref{fig:attn-time}, top), meaning that the coupling between the same pair of
actions barely changes across steps---the policy holds one consistent short-horizon plan and
executes through it.

In failed rollouts, the dots lose this regularity: they stall, wander, or slip backward while
the attention mass disperses (Figure~\ref{fig:attn-time}, bottom; Appendix~C renders a full
failing episode frame by frame). The couplings among the same future actions are being
continually revised, indicating that the policy fails to maintain a coherent plan. These
anomalies often emerge well before failure is evident in the task outcome, so the stability
of this drift provides a natural signal for online failure detection.

Based on this observation, we design TRACE, a lightweight detector: at each replan, a
convolutional encoder compresses the selected layer's attention map into a compact vector,
reading off the intra-chunk organization captured by the snapshot. A causal Transformer then
models the inter-chunk evolution of this vector sequence, tracking whether the plan keeps
flowing forward; because it attends only to chunks generated so far, its judgment is available
online by construction. TRACE emits a failure score at every execution step. The next section
formalizes this pipeline.

\section{Method}
\label{sec:method}

\subsection{Preliminaries}
\label{sec:prelim}

A VLA policy $\pi_\theta$ maps an observation $o_t$ and a language instruction $g$ to robot
actions. Flow-matching VLAs~\cite{black2024pi0,black2025pi05} generate an action chunk
$A_t=(a_t,\ldots,a_{t+H-1})\in\mathbb{R}^{H\times d_a}$, where $H$ is the chunk length and
$d_a$ is the action dimension. Starting from $A_t^{(0)}\sim\mathcal{N}(0,I)$, the policy uses
$N_{\mathrm d}$ Euler steps to integrate a learned velocity field over flow time
$\tau\in[0,1]$:
\[
  A_t^{(\tau+\delta)}
  =
  A_t^{(\tau)}
  +
  \delta\,v_\theta(A_t^{(\tau)},\tau\mid o_t,g),
  \qquad
  \delta=1/N_{\mathrm d}.
\]

The velocity field is produced by an $L$-layer Transformer action expert. At denoising step
$n$, its hidden states evolve as
\[
  X_{t,n}^{(\ell)}
  =
  F^{(\ell)}(X_{t,n}^{(\ell-1)}),
  \qquad \ell=1,\ldots,L,
\]
where $X_{t,n}^{(\ell)}$ is the token representation after layer $\ell$ and $F^{(\ell)}$ is
the corresponding Transformer layer. The self-attention module of each $F^{(\ell)}$ computes attention weights among all tokens,
of which we focus only on the action-to-action part---the sub-block whose queries and keys
are both action tokens---denoted
\[
  M_{t,n}^{(\ell)}
  \in[0,1]^{N_{\mathrm h}\times H\times H},
\]
where $N_{\mathrm h}$ is the number of attention heads. The robot executes the first $\Delta_{\mathrm r}$ actions before replanning. A rollout is
successful if the task predicate is satisfied before timeout and failed otherwise.

\subsection{Architecture}
\label{sec:arch}

\begin{figure}[!t]
\centering
\includegraphics[width=\columnwidth]{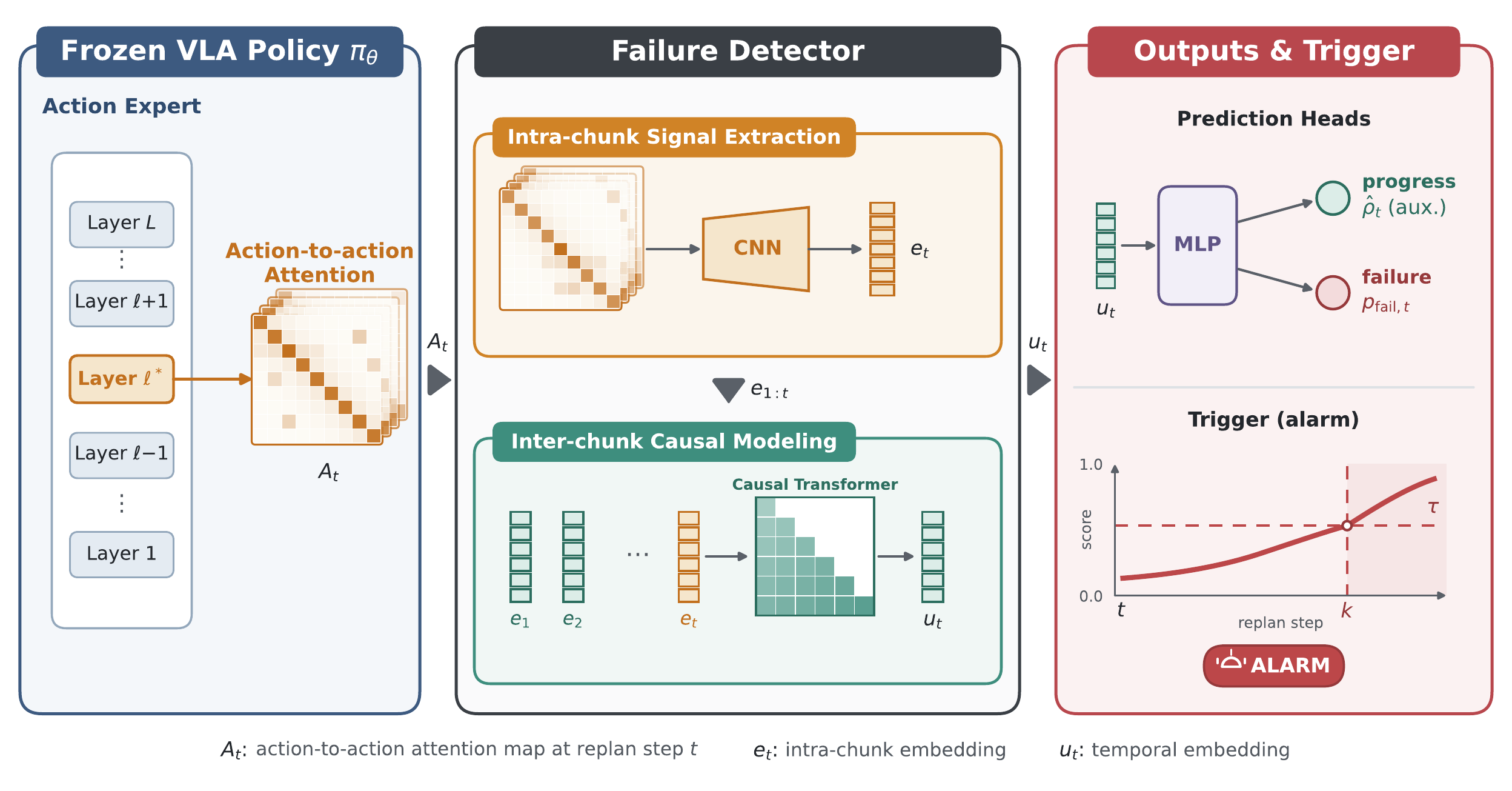}
\caption{TRACE architecture.}
\label{fig:trace-architecture}
\end{figure}

As shown in Figure~\ref{fig:trace-architecture}, the detector $f_\phi$ consists of two
components: intra-chunk signal extraction and inter-chunk causal modeling. At each
replanning step $t$, its input is the selected-layer attention averaged over denoising
steps and normalized per head with training-set statistics,
\[
  z_t
  =
  \operatorname{Norm}\!\left(
  \frac{1}{N_{\mathrm d}}
  \sum_{n=1}^{N_{\mathrm d}}M_{t,n}^{(\ell^\star)}
  \right)
  \in\mathbb{R}^{N_{\mathrm h}\times H\times H},
\]
and its output is
\[
  p_{\mathrm{fail},t} = f_\phi(z_{1:t}) \in [0,1],
\]
the predicted probability that the current rollout will ultimately fail, using only current
and past signals.

\paragraph{Intra-chunk signal extraction.}
A small CNN with $B_{\mathrm{s}}$ strided convolution blocks encodes each $z_t$ into a
$d_{\mathrm{f}}$-dimensional embedding that summarizes the action-to-action dependencies
within the current chunk. A suitable layer $\ell^\star$ can be selected either by visually
inspecting the attention drift or by the heuristic criterion in Section~\ref{sec:ablation}.

\paragraph{Inter-chunk causal modeling.}
A $B_{\mathrm{t}}$-layer Transformer with causal attention and rotary position embeddings
(RoPE) aggregates the embedding sequence into a representation $u_t$ that attends only to
steps $1, \ldots, t$. Two output heads share this trunk and differ only in their final MLPs: a
failure head $p_{\mathrm{fail},t} = \sigma(h_{\mathrm{fail}}(u_t))$ and a progress head
$\hat{\rho}_t = h_{\mathrm{prog}}(u_t)$, whose stalling progress estimate directly reflects
the hesitation of the Insight section; Section~\ref{sec:ablation} shows it improves overall
detection.

\paragraph{From score to trigger.}
At deployment, the raw probability is converted into a discrete alarm by smoothing and temporal
confirmation. With an exponential-moving-average coefficient $\alpha \in (0,1]$, the smoothed
score is
\[
  s_t = \alpha\, p_{\mathrm{fail},t} + (1-\alpha)\, s_{t-1},
\]
initialized at the first raw score, and the alarm fires at the first step $t$ such that
$s_{t'} > \tau$ for all $t' \in \{t-k+1, \ldots, t\}$: the smoothed score must exceed the
threshold $\tau$ for $k$ consecutive replanning steps. The operating rule is specified by
$(\tau, k, \alpha)$ and calibrated on validation rollouts; larger $\tau$ and $k$ and smaller
$\alpha$ all make the alarm more conservative.

\subsection{Training Details}
\label{sec:training}

We train with rollout-level outcome labels: successful rollouts receive failure label 0 at every
replanning step, and failed rollouts receive label 1. This supervision is coarse---early frames
of a failed rollout may not yet contain evidence of failure---so we evaluate the detector as an
online alarm rather than assuming every frame is separable (Appendix~A additionally reports a
label-refinement study that estimates a latent failure onset).

The loss combines the two heads,
\[
  \mathcal{L} = \mathcal{L}_{\mathrm{fail}}
  + \lambda_{\mathrm{p}}\, \mathcal{L}_{\mathrm{prog}}
  + \lambda_{\mathrm{m}}\, \mathcal{L}_{\mathrm{mono}},
\]
where $\mathcal{L}_{\mathrm{fail}}$ is class-weighted binary cross-entropy between
$p_{\mathrm{fail},t}$ and the rollout outcome, with weights inversely proportional to class
frequency so that the rarer failures are not swamped; $\mathcal{L}_{\mathrm{prog}}$ is a Huber
loss regressing $\hat{\rho}_t$ to the normalized timestep $t/T$ on successful rollouts only (on
failed rollouts progress is undefined and the term is masked); and
$\mathcal{L}_{\mathrm{mono}} = \sum_t \max(0, \hat{\rho}_{t-1} - \hat{\rho}_t)$ is a
monotonicity regularizer encouraging progress estimates that only accumulate
($\lambda_{\mathrm{p}} = 1$, $\lambda_{\mathrm{m}} = 0.5$). RoPE's relative positions discourage
the trivial strategy of counting absolute timesteps, which the progress objective would
otherwise invite.

\subsection{Online Deployment}
\label{sec:deploy}

Algorithm~\ref{alg:online} summarizes the online deployment loop, which takes the policy
$\pi_\theta$, the detector $f_\phi$, and the rule $(\tau,k,\alpha)$ as input and raises a
failure alarm online. Lines~3--5 form the core: each policy forward pass yields the action
chunk and the layer-$\ell^\star$ attention, which is reduced to $z_t$ and scored by
$f_\phi$; the remaining lines apply the smoothing-and-confirmation rule. Since TRACE reuses
attention from the policy's normal forward pass, it requires no additional policy queries
and incurs minimal overhead (Section~\ref{sec:overhead}).

\begin{algorithm}[t]
\caption{Online attention-map failure detection}
\label{alg:online}
\begin{algorithmic}[1]
\REQUIRE policy $\pi_\theta$, detector $f_\phi$, rule $(\tau, k, \alpha)$
\STATE $c \leftarrow 0$
\FOR{replanning step $t = 1, 2, 3, \ldots$}
  \STATE $A_t,\, \tilde{M}_t \leftarrow \pi_\theta(o_t, g)$
  \COMMENT{one forward pass; $\tilde{M}_t$: layer-$\ell^\star$ attention}
  \STATE $z_t \leftarrow \operatorname{Norm}\big(\mathrm{crop}_{H}(\mathrm{mean}_{\mathrm{denoise}}(\tilde{M}_t))\big)$
  \STATE $p_t \leftarrow f_\phi(z_{1:t})$
  \COMMENT{causal; uses current and past maps only}
  \STATE $s_t \leftarrow \alpha\, p_t + (1-\alpha)\, s_{t-1}$
  \COMMENT{$s_1 = p_1$}
  \IF{$s_t > \tau$} \STATE $c \leftarrow c + 1$ \ELSE \STATE $c \leftarrow 0$ \ENDIF
  \IF{$c \geq k$}
    \STATE raise failure alarm \COMMENT{monitor or halt}
  \ENDIF
  \STATE execute the first $\Delta_{\mathrm r}$ actions of $A_t$
\ENDFOR
\end{algorithmic}
\end{algorithm}

\section{Experiments}
\label{sec:exp}

\subsection{Experimental Setup}
\label{sec:setup}

\paragraph{Simulation.}
We evaluate on LIBERO~\cite{liu2023libero}, using LIBERO-10 as the main benchmark and the goal,
object, and spatial suites for cross-suite evaluation. Experiments cover the $\pi_0$ and
$\pi_{0.5}$ series~\cite{black2024pi0,black2025pi05}, and RhinoVLA~\cite{zhang2026rhinovla},
whose VLM backbone is Qwen3-VL. We report seen-task validation and unseen-task test results;
calibration conventions are stated with each table and detailed in Appendix~A.

\paragraph{Real robot.}
Real-world experiments use our fine-tuned $\pi_{0.5}$ policy deployed on an AgiBot
manipulator~\cite{bu2025agibotworld}. The tasks are language-conditioned pick-and-place
operations, including single and multiple grasps, different target objects, and different
object colors. Full settings are provided in Appendix~A.

\paragraph{Comparisons.}
We compare representatives of all three paradigms: Robometer~\cite{liang2026robometer} for
\emph{observation-based verification}, evaluated on paired rollouts (protocol in
Appendix~A); FIPER~\cite{romer2025fiper} for \emph{trajectory-uncertainty monitoring}; and
SAFE~\cite{gu2025safe}, TDQC~\cite{francismeretzki2026tdqc},
Hide-and-Seek~\cite{park2026hideandseek}, and training-free embedding baselines for
\emph{policy internal representation-based detection}, all evaluated on shared rollouts.
SAFE refers to its LSTM variant in the simulation tables. Because SAFE reports similar MLP and
LSTM performance while the MLP's cumulative score can encode rollout length, detailed SAFE-MLP
comparisons are deferred to Appendix~A.
Hide-and-Seek is not open-sourced, so we quote its published results where available.

\subsection{Metrics}
\label{sec:metrics}

We report three complementary metrics: episode AUC for threshold-free discrimination, bACC for
class-balanced performance at the deployed rule, and TWA for evaluating alarm timeliness.

\paragraph{AUC.}
Episode-level ROC-AUC computed from the maximum online failure score in each rollout. It measures
how well failed rollouts are ranked above successful ones, independently of a decision threshold.

\paragraph{bACC.}
Balanced accuracy at the deployed rule,
$\mathrm{bACC}=\tfrac{1}{2}(\mathrm{TPR}+\mathrm{TNR})$. It gives equal weight to detecting
failed rollouts and correctly classifying successful ones, making it suitable for imbalanced data.

\paragraph{TWA.}
Balanced timestep-wise accuracy, introduced by FIPER~\cite{romer2025fiper}, is
\[
\mathrm{TWA}
=
\frac{1}{2}\left(
\frac{1}{|\mathcal{P}|}
\sum_{i\in\mathcal{TP}}
\left(1-\frac{t_i}{T}\right)
+
\frac{|\mathcal{TN}|}{|\mathcal{N}|}
\right),
\]
where $\mathcal{P}$ and $\mathcal{N}$ are failed and successful rollouts, $t_i$ is the first
alarm time, and $T$ is the evaluation horizon. Undetected failures receive zero credit, so TWA
rewards early correct alarms while penalizing missed failures and false alarms. Following FIPER,
we refer to this balanced form as TWA.

\subsection{Simulation}
\label{sec:simulation}

\paragraph{$\pi$ series on LIBERO-10.}

\begin{table}[!t]
\centering
\footnotesize
\setlength{\tabcolsep}{0.9pt}
\renewcommand{\arraystretch}{0.94}
\begin{tabular}{lrrrrrr}
\toprule
& \multicolumn{3}{c}{Seen} & \multicolumn{3}{c}{Unseen} \\
\cmidrule(lr){2-4}\cmidrule(lr){5-7}
Method & AUC\up & bACC\up & TWA\up & AUC\up & bACC\up & TWA\up \\
\midrule
\multicolumn{7}{l}{\emph{$\pi_0$ policy}} \\
Ours & \textbf{.992} & \textbf{.965} & \underline{.821} & \textbf{.975} & \textbf{.904} & \textbf{.674} \\
SAFE~\venuetag{NeurIPS'25} & .928 & .920 & .806 & .685 & .574 & .514 \\
Hide-and-Seek$^\dagger$ & --- & .885 & .693 & --- & .892 & .705 \\
TDQC~\venuetag{ICML'26} & & & & & & \\
\quad LSTM-TD0 & \underline{.988} & \underline{.957} & .791 & \underline{.838} & \underline{.738} & \underline{.592} \\
\quad MLP-TD0 & .962 & .915 & .802 & .668 & .542 & .471 \\
Mahalanobis~\venuetag{NeurIPS'18} & .977 & .942 & \textbf{.836} & .774 & .683 & .559 \\
Cosine $k$-NN & .958 & .926 & .809 & .604 & .503 & .470 \\
FIPER~\venuetag{NeurIPS'25} & .920 & .881 & .618 & .807 & .590 & .400 \\
\midrule
\multicolumn{7}{l}{\emph{$\pi_{0.5}$ policy}} \\
Ours & \textbf{.990} & \textbf{.934} & \underline{.699} & \textbf{.964} & \textbf{.864} & \underline{.616} \\
SAFE~\venuetag{NeurIPS'25} & .778 & .763 & .640 & .681 & .618 & .497 \\
Hide-and-Seek & --- & --- & --- & --- & --- & --- \\
TDQC~\venuetag{ICML'26} & & & & & & \\
\quad LSTM-TD0 & \underline{.954} & \underline{.913} & .694 & \underline{.897} & \underline{.840} & \textbf{.678} \\
\quad MLP-TD0 & .924 & .867 & .676 & .754 & .663 & .544 \\
Mahalanobis~\venuetag{NeurIPS'18} & .901 & .818 & \textbf{.713} & .706 & .500 & .500 \\
Cosine $k$-NN & .800 & .780 & .653 & .457 & .468 & .428 \\
FIPER~\venuetag{NeurIPS'25} & .881 & .873 & .640 & .826 & .543 & .420 \\
\bottomrule
\end{tabular}
\caption{Failure detection with the $\pi$ series on LIBERO-10 (seen/unseen). SAFE denotes its
LSTM variant; $^\dagger$ marks paper-reported results from unavailable code.}
\label{tab:main-comparison}
\end{table}

Table~\ref{tab:main-comparison} compares detectors under $\pi_0$ and $\pi_{0.5}$. TRACE
ranks first in AUC and bACC across all policy--split settings and first or second in TWA. Under
the matched $\pi_{0.5}$ protocol, it improves AUC over the strongest baseline by 3.6 points on
seen tasks and 6.7 points on unseen tasks. The main split holds out tasks $\{0,3,9\}$ as unseen.
Appendix~D reports results for five alternative splits.
Table~\ref{tab:robometer-detection} additionally compares TRACE with Robometer, an external 4B
video-language reward model, on 200 paired LIBERO-10 rollouts under the same $\pi_{0.5}$
policy. TRACE outperforms Robometer across all detection metrics and alarms slightly earlier.

\begin{table}[!t]
\centering
\footnotesize
\setlength{\tabcolsep}{4.2pt}
\begin{tabular}{lrrrr}
\toprule
Method & AUC\up & bACC\up & TWA\up & Med.\ fire\dn \\
\midrule
Ours & \textbf{.982} & \textbf{.935} & \textbf{.705} & \textbf{.505} \\
Robometer~\venuetag{RSS'26} & .968 & .895 & .651 & .549 \\
\bottomrule
\end{tabular}
\caption{Paired TRACE--Robometer comparison on 200 LIBERO-10 rollouts under the same
$\pi_{0.5}$ policy. Med.\ fire is the normalized first-alarm position among correctly detected
failures (lower is earlier).}
\label{tab:robometer-detection}
\end{table}

\paragraph{$\pi_{0.5}$ on all four LIBERO suites.}

Using the same held-out task IDs, one detector is trained jointly on the seen tasks of all four
LIBERO suites.

\begin{table}[t]
\centering
\footnotesize
\setlength{\tabcolsep}{1.5pt}
\renewcommand{\arraystretch}{0.94}
\begin{tabular}{lrrrrrr}
\toprule
& \multicolumn{3}{c}{Seen} & \multicolumn{3}{c}{Unseen} \\
\cmidrule(lr){2-4}\cmidrule(lr){5-7}
Suite & AUC\up & bACC\up & TWA\up & AUC\up & bACC\up & TWA\up \\
\midrule
LIBERO-10 & .990 & .977 & .776 & .987 & .981 & .699 \\
Goal & 1.000 & 1.000 & .791 & .825 & .845 & .589 \\
Object & 1.000 & 1.000 & .775 & .938 & .938 & .754 \\
Spatial & 1.000 & 1.000 & .803 & 1.000 & 1.000 & .663 \\
\bottomrule
\end{tabular}
\caption{Cross-suite failure detection with $\pi_{0.5}$ on seen and unseen tasks (mean over
three seeds).}
\label{tab:other-suites}
\end{table}

Despite their heterogeneous trajectory lengths, Table~\ref{tab:other-suites} shows that TRACE
maintains strong generalization, with unseen-task AUC ranging from .825 to 1.000 across suites.

\paragraph{RhinoVLA on LIBERO-10.}

\begin{table}[t]
\centering
\footnotesize
\setlength{\tabcolsep}{0.9pt}
\renewcommand{\arraystretch}{0.94}
\begin{tabular}{lrrrrrr}
\toprule
& \multicolumn{3}{c}{Seen} & \multicolumn{3}{c}{Unseen} \\
\cmidrule(lr){2-4}\cmidrule(lr){5-7}
Method & AUC\up & bACC\up & TWA\up & AUC\up & bACC\up & TWA\up \\
\midrule
Ours & \textbf{.984} & \textbf{.943} & \underline{.682} & .966 & \underline{.859} & \textbf{.629} \\
SAFE~\venuetag{NeurIPS'25} & .963 & .907 & .681 & .959 & .839 & .592 \\
Hide-and-Seek & --- & --- & --- & --- & --- & --- \\
TDQC~\venuetag{ICML'26} & & & & & & \\
\quad LSTM-TD0 & \underline{.978} & \underline{.942} & .649 & .945 & .762 & .552 \\
\quad MLP-TD0 & .929 & .868 & .605 & .872 & .749 & \underline{.601} \\
Mahalanobis~\venuetag{NeurIPS'18} & .973 & .920 & \textbf{.690} & .844 & .589 & .511 \\
Cosine $k$-NN & .940 & .919 & .600 & \underline{.969} & \textbf{.900} & .568 \\
FIPER~\venuetag{NeurIPS'25} & .939 & .867 & .593 & \textbf{.971} & .592 & .377 \\
\bottomrule
\end{tabular}
\caption{Failure detection with RhinoVLA (Qwen3-VL backbone) on LIBERO-10 seen and unseen
tasks.}
\label{tab:rhinovla-comparison}
\end{table}

RhinoVLA~\cite{zhang2026rhinovla} replaces the PaliGemma-family backbone with Qwen3-VL. In
Table~\ref{tab:rhinovla-comparison}, TRACE leads seen-task AUC and bACC; on unseen tasks, it
achieves the best TWA while remaining within .005 of the best AUC. This indicates that attention drift remains informative across VLM
backbones.

\FloatBarrier
\subsection{Real-World Tasks}
\label{sec:realworld}

\begin{table}[!t]
\centering
\footnotesize
\setlength{\tabcolsep}{1.5pt}
\renewcommand{\arraystretch}{0.94}
\begin{tabular}{lrrr}
\toprule
Method & AUC\up & bACC\up & TWA\up \\
\midrule
Ours & \textbf{.995} & \textbf{.988} & \textbf{.688} \\
SAFE~\venuetag{NeurIPS'25} & .939 & \underline{.841} & .549 \\
TDQC MLP-TD0~\venuetag{ICML'26} & \underline{.944} & .837 & \underline{.634} \\
TDQC LSTM-TD0~\venuetag{ICML'26} & .476 & .468 & .453 \\
FIPER-RND~\venuetag{NeurIPS'25} & .817 & .524 & .395 \\
FIPER-ACE~\venuetag{NeurIPS'25} & .503 & .587 & .501 \\
FIPER-AND~\venuetag{NeurIPS'25} & .663 & .492 & .255 \\
Mahalanobis~\venuetag{NeurIPS'18} & .503 & .508 & .457 \\
Cosine $k$-NN & .688 & .500 & .500 \\
\bottomrule
\end{tabular}
\caption{Real-robot failure detection on 30 held-out AgiBot trajectories (means over seeds).}
\label{tab:realrobot}
\end{table}

Using the same detector design as in simulation, Table~\ref{tab:realrobot} shows that TRACE ranks
first in AUC, bACC, and TWA on the real AgiBot platform, exceeding the strongest baseline by
5.1 AUC points and 14.7 bACC points.

\subsection{Deployment Efficiency}
\label{sec:overhead}

\begin{figure}[!t]
\centering
\includegraphics[width=\columnwidth]{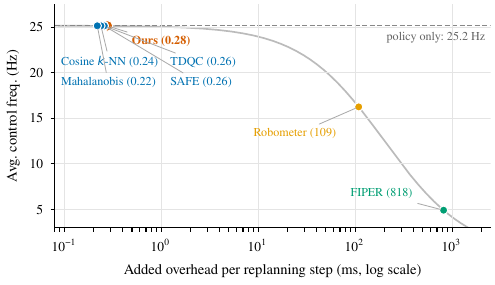}
\caption{Added overhead per replanning step vs.\ the resulting average action execution rate
(RTX 5090; the gray curve is the closed-loop relation). FIPER's overhead includes
${\sim}798$\,ms for its four extra policy action samples; Robometer is single-stream serving
including VLM inference.}
\label{fig:latency}
\end{figure}

TRACE adds only 0.015\% parameters and 21\,MiB of GPU memory, allowing the detector and
policy to run on the same GPU without additional policy queries.
With TRACE, the policy executes actions at 25.1\,Hz, compared with 25.2\,Hz for the policy
alone. The controller executes five actions per replanning step.
Figure~\ref{fig:latency} plots the added overhead per replanning step against the resulting
action execution rate. The internal-representation methods operate within 0.1\,Hz of the
policy-only rate. FIPER's extra action sampling and the external VLM reduce this rate.
Appendix~A gives a per-method latency breakdown.

\subsection{Ablation Studies}
\label{sec:ablation}

\paragraph{Does intra-chunk attention help?}
We replace the attention maps with the last-layer hidden state used by SAFE and
train the same causal Transformer. Across the five task splits of Appendix~D
(Table~\ref{tab:input-ablation}), this variant already improves over SAFE on all three
metrics for both policies, confirming the benefit of modeling inter-chunk evolution;
TRACE improves further on all three, indicating that attention maps preserve intra-chunk
information that hidden states lose, which is helpful for failure detection.

\begin{table}[!t]
\centering
\small
\begin{tabular}{lrr}
\toprule
Detector & $\pi_0$ AUC\up & $\pi_{0.5}$ AUC\up \\
\midrule
SAFE & .890$\pm$.052 & .649$\pm$.064 \\
Hidden states + causal Transformer & .923$\pm$.034 & .853$\pm$.076 \\
Ours & \textbf{.964}$\pm$.036 & \textbf{.980}$\pm$.011 \\
\bottomrule
\end{tabular}
\caption{Input-signal ablation: unseen AUC across the five task splits of Appendix~D
(mean$\pm$std over splits, three seeds per split).}
\label{tab:input-ablation}
\end{table}

\paragraph{Does the CNN front-end help?}
Table~\ref{tab:detector-ablation} shows that the CNN encoder retains comparable seen-task
performance while improving unseen-task AUC from .922 to .975 over hand-crafted summary
features.

\begin{table}[!t]
\centering
\small
\begin{tabular}{lrr}
\toprule
Front-end & Seen AUC & Unseen AUC \\
\midrule
$d_{\mathrm{stat}}$-dim.\ math features & 0.977 & 0.922 \\
$N_{\mathrm{h}}$-head maps + CNN encoder & \textbf{0.992} & \textbf{0.975} \\
\bottomrule
\end{tabular}
\caption{Signal-representation ablation under the $\pi_0$ seen/unseen protocol.}
\label{tab:detector-ablation}
\end{table}

\paragraph{Which attention layer to choose?}
The layer can be selected by visually inspecting the attention maps, and we additionally
design a heuristic score to assist the selection; it requires neither failure labels nor
detector training. Our motivation is that in a good layer, the high-attention regions of
successful rollouts migrate visibly toward the upper-left corner---the progress signature of
the Insight section, exhibited most clearly by the mid-depth layers in
Figure~\ref{fig:attn-layers}. The heuristic quantifies this migration. Over the replanning
steps of a successful rollout, we track two trajectories in normalized map coordinates: the
center of mass $c$ of the head-mean attention block, and the block position $b$, the
mass-weighted mean of its top-$K$ smoothed local maxima. Each trajectory is scored by its
up-left monotonicity $\mu$, the negated mean Spearman correlation of its coordinates against
time, and its up-left displacement $\delta$, the net travel over the rollout. Consistent
motion and visible travel must both hold, so the per-layer
score couples them geometrically,
\[
  S(\ell) = \mathbb{E}\!\left[\sqrt{[\mu(c)]_+\,[\delta(c)]_+} + \sqrt{[\mu(b)]_+\,[\delta(b)]_+}\right],
\]
with $[x]_+ = \max(x, 0)$ and the expectation over successful rollouts;
$\ell^\star = \arg\max_{\ell} S(\ell)$ (computation details in Appendix~A).
Table~\ref{tab:layer-ablation} shows that the layer
ranked highest by the heuristic also yields the best AUC and bACC on both seen and unseen
tasks, suggesting that the heuristic can effectively identify a good layer, preferably in
combination with visual inspection in practice.

\begin{table}[!t]
\centering
\small
\setlength{\tabcolsep}{2.5pt}
\begin{tabular}{llrrrr}
\toprule
Split & Layer & $S(\ell)$ & AUC\up & bACC\up & TWA\up \\
\midrule
Seen & 6 & .408 & .932$\pm$.039 & .899$\pm$.038 & .624$\pm$.053 \\
Seen & 12 & \textbf{.790} & \textbf{.962}$\pm$.021 & \textbf{.921}$\pm$.023 & .682$\pm$.050 \\
Seen & 17 & .403 & .913$\pm$.022 & .876$\pm$.015 & \textbf{.699}$\pm$.061 \\
\midrule
Unseen & 6 & .408 & .643$\pm$.055 & .685$\pm$.027 & .530$\pm$.029 \\
Unseen & 12 & \textbf{.790} & \textbf{.787}$\pm$.016 & \textbf{.722}$\pm$.021 & .521$\pm$.009 \\
Unseen & 17 & .403 & .572$\pm$.150 & .652$\pm$.093 & \textbf{.536}$\pm$.025 \\
\bottomrule
\end{tabular}
\caption{Attention-layer ablation after retraining the detector for each captured layer
(mean$\pm$std over three seeds).}
\label{tab:layer-ablation}
\end{table}

\begin{figure}[t]
\centering
\includegraphics[width=\columnwidth]{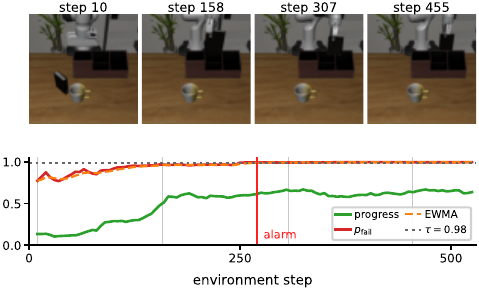}
\caption{Online trace of the two-head detector on a failing LIBERO-10 rollout. Four frames
sampled at roughly 150-step intervals are aligned with predicted progress, failure score,
its EWMA, and the alarm time.}
\label{fig:detector-online}
\end{figure}

\paragraph{Does the progress-aware second head help?}
Table~\ref{tab:head-ablation} shows that the progress-aware head improves all reported metrics:
for example, bACC increases from .933 to .944 while the false-positive rate decreases from
8.0\% to 6.7\%. Figure~\ref{fig:detector-online} further shows a rollout that fails
precisely by stalling: as the actions cease to make progress, the estimated progress
plateaus and the failure score rises, providing an interpretable indication of abnormal
execution.

\begin{table}[!t]
\centering
\small
\setlength{\tabcolsep}{3.5pt}
\begin{tabular}{lrrrrr}
\toprule
Objective & AUC\up & bACC\up & TWA\up & Rec.\ \%\up & FPR \%\dn \\
\midrule
Two-head & \textbf{0.990} & \textbf{0.944} & \textbf{0.712} & \textbf{95.5} & \textbf{6.7} \\
Failure-only & 0.989 & 0.933 & 0.699 & 94.6 & 8.0 \\
\bottomrule
\end{tabular}
\caption{Paired online ablation of the progress-aware and failure-only objectives on the same
500 LIBERO-10 rollouts.}
\label{tab:head-ablation}
\end{table}

\section{Conclusion}
\label{sec:conclusion}

This paper identifies a pattern in VLA action attention that can be used for online monitoring:
healthy execution exhibits stable, progress-tracking attention dynamics, whereas these dynamics
show early hesitation---stalled drift, oscillation, dispersion---before failure. Based on this
pattern, we design a lightweight two-head failure detector that outperforms reproduced baselines
across multiple VLA policies in simulation and on a real robot. The study also argues that VLA
failure detectors should be evaluated as online systems with explicit trigger rules and
alarm-timing metrics, rather than as offline classifiers alone.

Although our method can detect failures with relatively high accuracy and issue timely alarms,
we do not investigate failure recovery. Future work may explore rollback mechanisms and
attempts to select a better policy based on the alarm and progress signals this study provides.

\bibliography{aaai2027}

\begin{thebibliography}{25}
\providecommand{\natexlab}[1]{#1}

\bibitem[{Agia et~al.(2024)Agia, Sinha, Yang, Cao, Antonova, Pavone, and
  Bohg}]{agia2024stac}
Agia, C.; Sinha, R.; Yang, J.; Cao, Z.-a.; Antonova, R.; Pavone, M.; and Bohg,
  J. 2024.
\newblock Unpacking Failure Modes of Generative Policies: Runtime Monitoring of
  Consistency and Progress.
\newblock In \emph{Conference on Robot Learning}.

\bibitem[{{AgiBot-World-Contributors} et~al.(2025){AgiBot-World-Contributors},
  Bu, Cai, Chen, Cui, Ding, Feng, Gao, He, Hu et~al.}]{bu2025agibotworld}
{AgiBot-World-Contributors}; Bu, Q.; Cai, J.; Chen, L.; Cui, X.; Ding, Y.;
  Feng, S.; Gao, S.; He, X.; Hu, X.; et~al. 2025.
\newblock AgiBot World Colosseo: A Large-scale Manipulation Platform for
  Scalable and Intelligent Embodied Systems.
\newblock \emph{arXiv preprint arXiv:2503.06669}.

\bibitem[{Black et~al.(2025)Black, Brown, Darpinian, Dhabalia, Driess, Esmail,
  Equi, Finn, Fusai, Hausman et~al.}]{black2025pi05}
Black, K.; Brown, N.; Darpinian, J.; Dhabalia, K.; Driess, D.; Esmail, A.;
  Equi, M.; Finn, C.; Fusai, N.; Hausman, K.; et~al. 2025.
\newblock $\pi_{0.5}$: A Vision-Language-Action Model with Open-World
  Generalization.
\newblock In \emph{Conference on Robot Learning}.

\bibitem[{Black et~al.(2024)Black, Brown, Driess, Esmail, Equi, Finn, Fusai,
  Groom, Hausman, Ichter et~al.}]{black2024pi0}
Black, K.; Brown, N.; Driess, D.; Esmail, A.; Equi, M.; Finn, C.; Fusai, N.;
  Groom, L.; Hausman, K.; Ichter, B.; et~al. 2024.
\newblock $\pi_0$: A Vision-Language-Action Flow Model for General Robot
  Control.
\newblock \emph{arXiv preprint arXiv:2410.24164}.

\bibitem[{Clark et~al.(2019)Clark, Khandelwal, Levy, and
  Manning}]{clark2019bert}
Clark, K.; Khandelwal, U.; Levy, O.; and Manning, C.~D. 2019.
\newblock What Does BERT Look at? An Analysis of BERT's Attention.
\newblock In \emph{Proceedings of the ACL Workshop BlackboxNLP: Analyzing and
  Interpreting Neural Networks for NLP}.

\bibitem[{Du et~al.(2023)Du, Konyushkova, Denil, Raju, Landon, Hill,
  de~Freitas, and Cabi}]{du2023successvqa}
Du, Y.; Konyushkova, K.; Denil, M.; Raju, A.; Landon, J.; Hill, F.; de~Freitas,
  N.; and Cabi, S. 2023.
\newblock Vision-Language Models as Success Detectors.
\newblock \emph{arXiv preprint arXiv:2303.07280}.

\bibitem[{Duan et~al.(2024)Duan, Pumacay, Kumar, Wang, Tian, Yuan, Krishna,
  Fox, Mandlekar, and Guo}]{duan2024aha}
Duan, J.; Pumacay, W.; Kumar, N.; Wang, Y.~R.; Tian, S.; Yuan, W.; Krishna, R.;
  Fox, D.; Mandlekar, A.; and Guo, Y. 2024.
\newblock AHA: A Vision-Language-Model for Detecting and Reasoning Over
  Failures in Robotic Manipulation.
\newblock \emph{arXiv preprint arXiv:2410.00371}.

\bibitem[{Francis-Meretzki et~al.(2026)Francis-Meretzki, Mutti, Romano, and
  Tamar}]{francismeretzki2026tdqc}
Francis-Meretzki, S.; Mutti, M.; Romano, Y.; and Tamar, A. 2026.
\newblock Temporal Difference Calibration in Sequential Tasks: Application to
  Vision-Language-Action Models.
\newblock In \emph{International Conference on Machine Learning}.

\bibitem[{Grislain et~al.(2026)Grislain, Rahimi, Sigaud, and
  Chetouani}]{grislain2026ifailsense}
Grislain, C.; Rahimi, H.; Sigaud, O.; and Chetouani, M. 2026.
\newblock {I-FailSense}: Towards General Robotic Failure Detection with
  Vision-Language Models.
\newblock In \emph{IEEE International Conference on Robotics and Automation}.

\bibitem[{Gu et~al.(2025)Gu, Ju, Sun, Gilitschenski, Nishimura, Itkina, and
  Shkurti}]{gu2025safe}
Gu, Q.; Ju, Y.; Sun, S.; Gilitschenski, I.; Nishimura, H.; Itkina, M.; and
  Shkurti, F. 2025.
\newblock SAFE: Multitask Failure Detection for Vision-Language-Action Models.
\newblock In \emph{Advances in Neural Information Processing Systems}.

\bibitem[{Kim et~al.(2024)Kim, Pertsch, Karamcheti, Xiao, Balakrishna, Nair,
  Rafailov, Foster, Lam, Sanketi, Vuong, Kollar, Burchfiel, Tedrake, Sadigh,
  Finn, Levine, and Liang}]{kim2024openvla}
Kim, M.~J.; Pertsch, K.; Karamcheti, S.; Xiao, T.; Balakrishna, A.; Nair, S.;
  Rafailov, R.; Foster, E.; Lam, G.; Sanketi, P.; Vuong, Q.; Kollar, T.;
  Burchfiel, B.; Tedrake, R.; Sadigh, D.; Finn, C.; Levine, S.; and Liang, P.
  2024.
\newblock OpenVLA: An Open-Source Vision-Language-Action Model.
\newblock \emph{arXiv preprint arXiv:2406.09246}.

\bibitem[{Lee et~al.(2018)Lee, Lee, Lee, and Shin}]{lee2018mahalanobis}
Lee, K.; Lee, K.; Lee, H.; and Shin, J. 2018.
\newblock A Simple Unified Framework for Detecting Out-of-Distribution Samples
  and Adversarial Attacks.
\newblock In \emph{Advances in Neural Information Processing Systems}.

\bibitem[{Liang et~al.(2026)Liang, Korkmaz, Zhang, Hwang, Anwar, Kaushik, Shah,
  Huang, Zettlemoyer, Fox, Xiang, Li, Bobu, Gupta, Tu, B{\i}y{\i}k, and
  Zhang}]{liang2026robometer}
Liang, A.; Korkmaz, Y.; Zhang, J.; Hwang, M.; Anwar, A.; Kaushik, S.; Shah, A.;
  Huang, A.~S.; Zettlemoyer, L.; Fox, D.; Xiang, Y.; Li, A.; Bobu, A.; Gupta,
  A.; Tu, S.; B{\i}y{\i}k, E.; and Zhang, J. 2026.
\newblock Robometer: Scaling General-Purpose Robotic Reward Models via
  Trajectory Comparisons.
\newblock In \emph{Robotics: Science and Systems}.

\bibitem[{Liu et~al.(2023)Liu, Zhu, Gao, Feng, Liu, Zhu, and
  Stone}]{liu2023libero}
Liu, B.; Zhu, Y.; Gao, C.; Feng, Y.; Liu, Q.; Zhu, Y.; and Stone, P. 2023.
\newblock LIBERO: Benchmarking Knowledge Transfer for Lifelong Robot Learning.
\newblock In \emph{Advances in Neural Information Processing Systems}.

\bibitem[{Liu, Bahety, and Song(2023)}]{liu2023reflect}
Liu, Z.; Bahety, A.; and Song, S. 2023.
\newblock REFLECT: Summarizing Robot Experiences for Failure Explanation and
  Correction.
\newblock In \emph{Conference on Robot Learning}.

\bibitem[{{Octo Model Team} et~al.(2024){Octo Model Team}, Ghosh, Walke,
  Pertsch, Black, Mees, Dasari, Hejna, Xu, Luo et~al.}]{ghosh2024octo}
{Octo Model Team}; Ghosh, D.; Walke, H.; Pertsch, K.; Black, K.; Mees, O.;
  Dasari, S.; Hejna, J.; Xu, C.; Luo, J.; et~al. 2024.
\newblock Octo: An Open-Source Generalist Robot Policy.
\newblock In \emph{Robotics: Science and Systems}.

\bibitem[{Olsson et~al.(2022)Olsson, Elhage, Nanda, Joseph, DasSarma, Henighan,
  Mann, Askell, Bai, Chen et~al.}]{olsson2022induction}
Olsson, C.; Elhage, N.; Nanda, N.; Joseph, N.; DasSarma, N.; Henighan, T.;
  Mann, B.; Askell, A.; Bai, Y.; Chen, A.; et~al. 2022.
\newblock In-context Learning and Induction Heads.
\newblock \emph{arXiv preprint arXiv:2209.11895}.

\bibitem[{Park et~al.(2026)Park, Li, Oh, Yeh, Kira, Hagenow, and
  Li}]{park2026hideandseek}
Park, S.; Li, W.; Oh, C.; Yeh, S.; Kira, Z.; Hagenow, M.; and Li, S. 2026.
\newblock Hide-and-Seek in Trajectories: Discovering Failure Signals for VLA
  Runtime Monitoring.
\newblock \emph{arXiv preprint arXiv:2605.30834}.

\bibitem[{R{\"o}mer et~al.(2025)R{\"o}mer, Kobras, Worbis, and
  Schoellig}]{romer2025fiper}
R{\"o}mer, R.; Kobras, A.; Worbis, L.; and Schoellig, A.~P. 2025.
\newblock Failure Prediction at Runtime for Generative Robot Policies.
\newblock In \emph{Advances in Neural Information Processing Systems}.

\bibitem[{Xiao et~al.(2024)Xiao, Tian, Chen, Han, and
  Lewis}]{xiao2024attentionsink}
Xiao, G.; Tian, Y.; Chen, B.; Han, S.; and Lewis, M. 2024.
\newblock Efficient Streaming Language Models with Attention Sinks.
\newblock In \emph{International Conference on Learning Representations}.

\bibitem[{Xu et~al.(2025)Xu, Nguyen, Dixon, Rodriguez, Miller, Lee, Shah,
  Ambrus, Nishimura, and Itkina}]{xu2025faildetect}
Xu, C.; Nguyen, T.~K.; Dixon, E.; Rodriguez, C.; Miller, P.; Lee, R.; Shah, P.;
  Ambrus, R.; Nishimura, H.; and Itkina, M. 2025.
\newblock Can We Detect Failures Without Failure Data? Uncertainty-Aware
  Runtime Failure Detection for Imitation Learning Policies.
\newblock In \emph{Robotics: Science and Systems}.

\bibitem[{Zhang et~al.(2026)Zhang, Zhou, Ding, He, Gao, Chen, Zhang, Yu, Xu, Xu
  et~al.}]{zhang2026rhinovla}
Zhang, C.; Zhou, C.; Ding, G.; He, G.; Gao, H.; Chen, J.; Zhang, J.; Yu, L.;
  Xu, N.; Xu, P.; et~al. 2026.
\newblock RhinoVLA Technical Report.
\newblock \emph{arXiv preprint arXiv:2606.07383}.

\bibitem[{Zheng et~al.(2026)Zheng, Marri, Choudhuri, Planche, Gao, Nguyen,
  Chen, Chowdhary, and Wu}]{zheng2026failingforward}
Zheng, M.; Marri, S.; Choudhuri, A.; Planche, B.; Gao, Z.; Nguyen, V.~N.; Chen,
  T.; Chowdhary, G.; and Wu, Z. 2026.
\newblock Failing Forward: Adaptive Failure-Informed Learning for
  Vision-Language-Action Models.
\newblock \emph{arXiv preprint arXiv:2605.08434}.

\bibitem[{Zhou et~al.(2025)Zhou, Su, Chi, Zhang, Wang, Huang, Sheng, and
  Wang}]{zhou2025codeasmonitor}
Zhou, E.; Su, Q.; Chi, C.; Zhang, Z.; Wang, Z.; Huang, T.; Sheng, L.; and Wang,
  H. 2025.
\newblock Code-as-Monitor: Constraint-aware Visual Programming for Reactive and
  Proactive Robotic Failure Detection.
\newblock In \emph{IEEE/CVF Conference on Computer Vision and Pattern
  Recognition}.

\bibitem[{Zitkovich et~al.(2023)Zitkovich, Yu, Xu, Xu, Xiao, Xia, Wu, Wohlhart,
  Welker, Wahid et~al.}]{zitkovich2023rt2}
Zitkovich, B.; Yu, T.; Xu, S.; Xu, P.; Xiao, T.; Xia, F.; Wu, J.; Wohlhart, P.;
  Welker, S.; Wahid, A.; et~al. 2023.
\newblock RT-2: Vision-Language-Action Models Transfer Web Knowledge to Robotic
  Control.
\newblock In \emph{Conference on Robot Learning}.

\end{thebibliography}

\appendix

\section{Appendix A: Experimental Details, Calibration, and Additional Results}
\label{app:trigger-rules}

\paragraph{Simulation protocol and data splits.}
LIBERO tasks $\{1,2,4,5,6,7,8\}$ are treated as seen and tasks $\{0,3,9\}$ as unseen. The seen
rollouts are divided 3:1 into training and validation sets; evaluation uses seen-task validation
and all unseen-task rollouts. The LIBERO-10 policy comparison uses this split, while the
cross-suite experiment applies the same held-out task indices to the goal, object, and spatial
suites. All compared detectors receive the same rollouts. Except where a table explicitly
reports a per-suite best operating point, thresholds and temporal rules are selected using
seen-task validation and transferred unchanged to unseen tasks.

\paragraph{Real-robot data protocol.}
The AgiBot tasks are language-conditioned pick-and-place operations over colored objects, with
six command variants using black, red, white, and their pairwise combinations. We recorded 120
trajectories in six sessions: 90 trajectories are used for training and 30 for testing (21
successes and 9 failures). The split is session-level, so no collection session occurs on both
sides. The policy is our fine-tuned $\pi_{0.5}$ model with 18 action-expert layers and 8
attention heads; the remaining evaluation procedure follows the simulation protocol. Reported
entries are means over seeds with standard deviation at most .090, and SAFE uses the available
real-robot MLP reproduction.

\paragraph{External-VLM comparison protocol.}
The Robometer comparison in Table~\ref{tab:robometer-detection} uses the released
Robometer-4B-LIBERO checkpoint, which is
fine-tuned on all LIBERO suites. For a matched all-seen comparison, TRACE is trained for 35 fixed
epochs on 500 historical LIBERO-10 rollouts (50 per task; 391 successes and 109 failures).
Calibration uses 50 disjoint rollouts (42 successes and 8 failures), and evaluation uses
another 200 paired rollouts (170 successes and 30 failures). Each pair observes the exact same
$\pi_{0.5}$ policy execution. The reported Robometer rule uses a 12-step correlation window,
correlation threshold $-0.3$, and $k=1$; TRACE uses
$(\tau,k,\alpha)=(0.945,1,1.0)$.

\begin{table}[!t]
\centering
\footnotesize
\setlength{\tabcolsep}{2.5pt}
\begin{tabular}{lrr}
\toprule
Test metric & Robometer & TRACE \\
\midrule
AUC & .9680 & \textbf{.9818} \\
bACC & .8951 & \textbf{.9353} \\
TWA & .6514 & \textbf{.7050} \\
Recall & 86.67\% & \textbf{90.00\%} \\
TNR & 92.35\% & \textbf{97.06\%} \\
FPR & 7.65\% & \textbf{2.94\%} \\
TP / FP / TN / FN & 26 / 13 / 157 / 4 & \textbf{27 / 5 / 165 / 3} \\
Median fire fraction (TP only) & .5485 & \textbf{.5049} \\
\bottomrule
\end{tabular}
\caption{Detailed operating-rule results for the paired TRACE--Robometer comparison. Median
fire fraction is computed over true positives only.}
\label{tab:appendix-robometer-detailed}
\end{table}

Robometer's separate terminal task-completion head reaches 95.0\% accuracy at its native 0.5
threshold. This is a supplementary completion-prediction result rather than the online
failure-alarm task evaluated above. Robometer has 4{,}447{,}004{,}940 parameters; its
109.04\,ms latency is averaged over 2{,}998 single-stream calibration replans and includes
preprocessing, HTTP transport, and VLM inference. TRACE has 542{,}562 parameters and costs
0.28\,ms per replan, including 0.05\,ms of map preparation and 0.23\,ms of detector inference.

\begin{figure}[!t]
\centering
\includegraphics[width=\columnwidth]{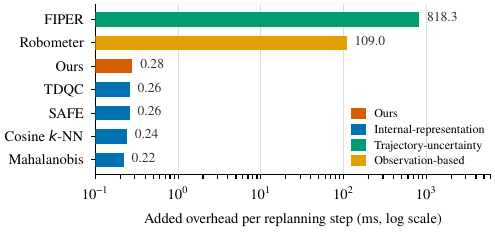}
\caption{Total added overhead per replanning step (log scale), colored by paradigm. FIPER
includes ${\sim}798$\,ms for its four extra policy action samples; Robometer is single-stream
serving including VLM inference.}
\label{fig:latency-appendix}
\end{figure}

\paragraph{Per-method latency breakdown.}
Figure~\ref{fig:latency-appendix} reports the total added overhead per replanning step behind
Figure~\ref{fig:latency}, measured on a shared RTX 5090 benchmark with identical timing
boundaries (score computation plus on-device input preparation plus any extra feature
acquisition). SAFE denotes its LSTM variant, whose per-step cost we measured to be identical
to TDQC LSTM-TD0's (the two share the same LSTM architecture).

\paragraph{SAFE-MLP and rollout length.}
SAFE reports similar performance for its MLP and LSTM variants~\cite{gu2025safe}. We use the
LSTM variant as SAFE in the main text because SAFE-MLP accumulates per-step scores and can
therefore encode rollout length. This is a strong shortcut on LIBERO: failed rollouts reach the
step cap, whereas successful rollouts terminate early. Table~\ref{tab:appendix-safe-mlp-libero}
isolates the effect by reporting both complete rollouts and SAFE's length-controlled protocol,
which truncates every rollout at the task-specific minimum length.

\begin{table}[H]
\centering
\scriptsize
\setlength{\tabcolsep}{1.4pt}
\renewcommand{\arraystretch}{0.94}
\begin{tabular}{lrrrrrr}
\toprule
& \multicolumn{3}{c}{Seen} & \multicolumn{3}{c}{Unseen} \\
\cmidrule(lr){2-4}\cmidrule(lr){5-7}
Protocol and method & AUC\up & bACC\up & TWA\up & AUC\up & bACC\up & TWA\up \\
\midrule
\multicolumn{7}{l}{\emph{$\pi_0$ policy}} \\
Full: Ours & .992 & .965 & .821 & .975 & .904 & .674 \\
Full: SAFE-MLP & 1.000 & 1.000 & .519 & 1.000 & 1.000 & .519 \\
Length-ctrl.: Ours & .881 & .892 & .840 & .643 & .581 & .525 \\
Length-ctrl.: SAFE-MLP & .686 & .706 & .520 & .593 & .500 & .500 \\
\midrule
\multicolumn{7}{l}{\emph{$\pi_{0.5}$ policy}} \\
Full: Ours & .990 & .934 & .699 & .964 & .864 & .616 \\
Full: SAFE-MLP & .900 & .872 & .531 & .822 & .653 & .516 \\
Length-ctrl.: Ours & .808 & .762 & .578 & .598 & .580 & .530 \\
Length-ctrl.: SAFE-MLP & .740 & .677 & .509 & .702 & .550 & .367 \\
\midrule
\multicolumn{7}{l}{\emph{RhinoVLA policy}} \\
Full: Ours & .984 & .943 & .682 & .966 & .859 & .629 \\
Full: SAFE-MLP & 1.000 & 1.000 & .505 & 1.000 & 1.000 & .505 \\
Length-ctrl.: Ours & .763 & .725 & .589 & .779 & .569 & .526 \\
Length-ctrl.: SAFE-MLP & .589 & .612 & .282 & .748 & .500 & .103 \\
\bottomrule
\end{tabular}
\caption{SAFE-MLP comparison on LIBERO-10 under full-rollout and task-minimum
length-controlled protocols.}
\label{tab:appendix-safe-mlp-libero}
\end{table}

On $\pi_0$ and RhinoVLA, full-rollout SAFE-MLP nearly duplicates a length-only classifier:
AUC and bACC saturate at 1.000, but TWA stays near .5 because alarms arrive close to the step
cap. The advantage largely disappears after truncation. Our detector retains substantially
stronger balanced accuracy or timeliness in the length-controlled comparisons.

\paragraph{Implementation constants and symbol mapping.}
The main text uses symbols to separate the method from one policy instantiation. In our experiments,
the selected zero-indexed action-expert layer is $\ell^\star=12$ among $L=18$ layers; the input has
$N_{\mathrm{h}}=8$ attention heads and action horizon $H=80$; each policy call uses
$N_{\mathrm{d}}=10$ denoising steps and the controller replans every
$\Delta_{\mathrm{r}}=5$ environment steps. The detector uses $B_{\mathrm{s}}=3$ spatial CNN blocks,
a $d_{\mathrm{f}}=192$ per-frame embedding, and a $B_{\mathrm{t}}=3$-layer temporal Transformer.
The compressed baseline has $d_{\mathrm{stat}}=21$ statistics, while the fused final-layer hidden
state has width $d_{\mathrm{hid}}=1024$.

\paragraph{Layer-selection heuristic: computation details.}
The score $S(\ell)$ of the main text is computed as follows. For each successful rollout and
each candidate layer, the head-mean action-to-action attention at replanning step
$r = 1, \dots, R$ is normalized into a distribution $P_r$ over the $H \times H$ grid, with
all coordinates divided by $H - 1$ so that the maps live on the unit square (origin at the
upper-left corner). The center of mass $c_r$ is the mean position of $P_r$. For the block
position $b_r$, $P_r$ is smoothed by a Gaussian filter ($\sigma = 1$); its local maxima
(under a $3 \times 3$ maximum filter) are pruned by greedy non-maximum suppression with a
minimum distance of 8 cells, and the strongest $K = 3$ surviving peaks are kept, each
weighted by the mass of $P_r$ in an $11 \times 11$ window around it; $b_r$ is the
weight-averaged position of these peaks, falling back to $c_r$ when no peak is found. For a
trajectory with components $(\mathrm{row}_r, \mathrm{col}_r)$, the monotonicity is
$\mu = -\tfrac{1}{2}[\rho_{\mathrm s}(\mathrm{row}, r) + \rho_{\mathrm s}(\mathrm{col}, r)]$,
where $\rho_{\mathrm s}$ is the Spearman rank correlation against the frame index, and the
displacement is
$\delta = -\tfrac{1}{2}[(\overline{\mathrm{row}}_{\mathrm{last}} -
\overline{\mathrm{row}}_{\mathrm{first}}) + (\overline{\mathrm{col}}_{\mathrm{last}} -
\overline{\mathrm{col}}_{\mathrm{first}})]$, where the averages are over the first and last
$\lfloor R/5 \rfloor$ frames, which makes $\delta$ robust to per-frame jitter. Positive
$\mu$ and $\delta$ indicate consistent and visible motion toward the upper-left corner.
Both quantities are computed for $c$ and $b$, combined per rollout as in the main-text
formula, and $S(\ell)$ averages this combination over successful rollouts. The procedure
uses successful rollouts only and has no learned parameters.

\paragraph{Rule parameters.}
An operating rule is a triple $(\tau, k, \alpha)$ applied to the per-replanning-step failure
scores $p_{\mathrm{fail},t}$ (Algorithm~\ref{alg:online}):
\begin{itemize}
  \item $\alpha \in (0, 1]$ is the exponential-moving-average coefficient of the smoothed score
  $s_t = \alpha\, p_{\mathrm{fail},t} + (1-\alpha)\, s_{t-1}$. $\alpha = 1$ disables smoothing
  (the raw score is used); smaller values average over a longer history and suppress single-step
  spikes.
  \item $\tau \in (0, 1)$ is the alarm threshold that the smoothed score $s_t$ must exceed.
  \item $k \geq 1$ is the temporal-confirmation length: the alarm fires only after $s_t > \tau$
  holds for $k$ consecutive replanning steps, so transient threshold crossings shorter than $k$
  steps are ignored.
\end{itemize}
Larger $\tau$ and $k$ and smaller $\alpha$ all make the rule more conservative---fewer false
alarms at the cost of later detection.

\paragraph{Score saturation and threshold range.}
The failure probability $p_{\mathrm{fail}}$ saturates high: on failing rollouts it approaches
0.99, while on successful rollouts it plateaus around a median of 0.35 with occasional excursions.
Useful thresholds therefore lie in the upper range of $[0,1]$, and a low default threshold (e.g.\
0.5) produces excessive false alarms. All calibration grids extend to $\tau = 0.98$.

\paragraph{Calibration grid.}
Operating rules are selected over a grid of twelve thresholds ($\tau$ from 0.30 to 0.80 in steps
of 0.10, then $0.85, 0.90, 0.92, 0.94, 0.96, 0.98$), confirmation lengths $k \in \{1, 2, 3\}$,
and EWMA coefficients $\alpha \in \{1.0, 0.5, 0.3\}$, by maximizing balanced
accuracy on the calibration split (seen-task validation for the seen/unseen and SAFE-matched
experiments; held-out validation rollouts for the all-suite experiments). The selected rule is
then transferred unchanged to the test split.

\paragraph{Operating points of the main comparison (Table~\ref{tab:main-comparison}).}
For the $\pi_{0.5}$ main comparison, our detector's rule is selected per seed on seen-task
validation by maximizing TWA subject to FPR $\leq$ 15\%, over an extended grid ($\tau$ from 0.30
to 0.99 in steps of 0.005, $k \in \{1,\dots,5\}$, $\alpha \in \{1.0, 0.7, 0.5, 0.3\}$); baseline
rules are selected on the same split by maximizing bACC, following each method's convention. The
selected rules $(\tau, k, \alpha)$ for the three seeds are $(0.865, 2, 1.0)$, $(0.900, 2, 1.0)$,
and $(0.940, 4, 0.7)$; all are transferred unchanged to the unseen tasks. Seed 2 saturates later
and therefore selects a higher threshold---score calibration varies across training runs, so a
single fixed threshold shared across seeds is not viable, and per-seed validation calibration is
required. At the conventional bACC-maximizing points the same checkpoints read bACC .959/.920 and
TWA .624/.610 (seen/unseen); the TWA calibration trades a 2.5-point seen-bACC cost for
earlier alarms.

\paragraph{Online visualization and paired head-ablation protocol.}
Figure~\ref{fig:detector-online} uses
$(\tau,k,\alpha)=(0.98,3,0.3)$. For Table~\ref{tab:head-ablation}, both detectors score the same
500 fresh LIBERO-10 rollouts (389 successes and 111 failures) under the shared rule
$(\tau,k,\alpha)=(0.88,4,0.5)$.

\paragraph{Baseline reproduction details.}
SAFE features are captured at the last denoising step (the official configuration averages all
$N_{\mathrm{d}}$); SAFE-MLP uses one seed. For each policy, SAFE-LSTM uses its official
one-layer, 256-dimensional full-history LSTM for 1{,}000 epochs and three seeds; we sweep the
official learning-rate/regularization grid, select by mean seen-task AUC under SAFE's
validation protocol, and report the frozen configuration under the full-rollout view. TDQC
MLP-TD0 and LSTM-TD0 run on the same features with the same last-denoising-step deviation
(3 seeds each), together with the training-free Mahalanobis and cosine $k$-NN embedding
baselines from SAFE's baseline suite. FIPER combines RND-OE trained on successful rollouts
only (3 seeds) with its deterministic action-chunk-entropy score per its AND rule via
empirical-CDF normalization, with the observation embedding taken from the same
pre-projection features and $B{=}5$ sampled chunks as collected. Thresholds for all methods
are selected on seen-task validation only and transferred unchanged to unseen tasks.
Simulation SAFE-MLP results are reported separately in
Table~\ref{tab:appendix-safe-mlp-libero}; the simulation main comparison reports the three-seed
SAFE-LSTM reproduction under the shorter name SAFE. Hide-and-Seek is the only non-public
baseline, so its available entries are quoted from the paper rather than reproduced.

\paragraph{Per-suite rules for the cross-suite experiment.}
Table~\ref{tab:other-suites} reports bACC and TWA at the per-suite best operating rule over
the extended grid ($\tau \in [0.30, 0.995]$ in steps of 0.005, $k \in \{1,\dots,5\}$,
$\alpha \in \{1.0, 0.7, 0.5, 0.3\}$), following the convention of
Table~\ref{tab:layer-ablation}. Calibrating the rules on seen-task validation instead
(maximizing TWA subject to FPR $\leq 15\%$, transferred unchanged) is limited by the small
per-suite calibration sets---goal, object, and spatial contribute only 3/2/1 validation
failures---and yields bACC/TWA of .932/.656 on LIBERO-10, .971/.646 on spatial, and
.870/.723 on object, but collapses on goal (.644/.468), whose unseen tasks shift the
success-score scale upward relative to its seen tasks. Making absolute-threshold rules robust
to such per-suite score shift is an open problem.

\paragraph{Operating-point sweep on LIBERO-10.}
Table~\ref{tab:l10-operating-points} shows operating points on 500 frozen LIBERO-10 rollouts
(413 successes and 87 failures; episode AUC 0.995, or 0.994 after EWMA smoothing). The most
conservative rule detects 93.1\% of
failures at 1.9\% FPR. Lowering the threshold trades false positives for earlier alarms: at
$\tau=0.7930$ the detector catches 98.9\% of failures, raising TWA from 0.664
to 0.805 while FPR grows to 12.1\%. The choice among these points is application-dependent; we
use validation-calibrated points for all comparisons.

\begin{table}[t]
\centering
\small
\begin{tabular}{lrrrr}
\toprule
Rule $(\tau,k,\alpha)$ & Rec.\ \%\up & FPR \%\dn & bACC & TWA \\
\midrule
$(0.980,3,0.3)$ & 93.1 & 1.9 & 0.956 & 0.664 \\
$(0.954,3,0.3)$ & 96.6 & 4.6 & 0.960 & 0.711 \\
$(0.951,2,1.0)$ & 98.9 & 6.1 & \textbf{0.964} & 0.743 \\
$(0.888,3,0.3)$ & 97.7 & 9.7 & 0.940 & 0.795 \\
$(0.793,3,0.3)$ & 98.9 & 12.1 & 0.934 & 0.805 \\
\bottomrule
\end{tabular}
\caption{LIBERO-10 online operating points on 500 frozen rollouts.}
\label{tab:l10-operating-points}
\end{table}

\paragraph{Threshold sensitivity on LIBERO-10.}
On the 500 frozen LIBERO-10 rollouts, recall is nearly threshold-insensitive (97--100\% across
$\tau \in [0.6, 0.98]$); the threshold instead controls the false-positive rate and the alarm
time. Raising $\tau$ from 0.60 to 0.98 reduces FPR from 19\% to 1\% at the cost of
substantially later alarms. The bACC-optimal rule on this set is
$(0.951, 2, 1.0)$ with bACC 0.964 (Table~\ref{tab:l10-operating-points}).

\paragraph{Seen/unseen transfer across seeds and objectives.}
Table~\ref{tab:seen-unseen} reports mean$\pm$std over three random seeds for both training
objectives under the seen/unseen split, with operating points selected on seen-task validation
by bACC. The seen-task validation set contains 223 rollouts (approximately 110 failures), and
the unseen test set contains 315 rollouts (33 failures) from tasks absent during training.
Seen-task detection is essentially preserved (AUC $\approx 0.99$), and unseen-task AUC remains
0.96--0.98. A single-seed online spot check confirms the transfer trend (seen AUC 0.991, unseen
0.817 over 100 fresh rollouts), but the unseen group contained only four failures, so we treat
online unseen performance as indicative. Unseen-task alarms also tend to arrive later, consistent
with the detector relying on task-generic late failure
signatures when task-specific context is unavailable.

\begin{table}[t]
\centering
\small
\setlength{\tabcolsep}{2.5pt}
\begin{tabular}{llrrrr}
\toprule
Split & Objective & AUC\up & bACC\up & Rec.\ \%\up & FPR \%\dn \\
\midrule
Seen & two-head & .990$\pm$.007 & .959$\pm$.010 & 97.5$\pm$2.3 & 5.6$\pm$2.4 \\
Seen & fail-only & .987$\pm$.007 & .960$\pm$.013 & 96.7$\pm$1.5 & 4.7$\pm$3.7 \\
Unseen & two-head & .964$\pm$.024 & .920$\pm$.040 & 91.9$\pm$2.9 & 7.9$\pm$8.9 \\
Unseen & fail-only & .976$\pm$.010 & .924$\pm$.011 & 86.9$\pm$1.4 & 2.0$\pm$2.1 \\
\bottomrule
\end{tabular}
\caption{Seen/unseen task generalization on LIBERO-10 (mean$\pm$std over three seeds).}
\label{tab:seen-unseen}
\end{table}

\paragraph{Composition of the compressed front-end.}
The $d_{\mathrm{stat}}{=}21$-dimensional baseline of Table~\ref{tab:detector-ablation}
summarizes each replanning step's head-averaged $H \times H$ attention map by seven global
moments (row/column center of mass, row/column spread, row-column correlation, normalized
entropy, and mean action-block mass), the top three attention peaks after smoothing and
non-maximum suppression (position, weight, and spread each; 12 dimensions), and the
frame-to-frame velocity of the center of mass (2 dimensions). Besides the unseen-task gap
reported in the main text, the compressed variant also overfits much earlier than the CNN
front-end (validation-selected epoch 5 vs.\ 25).

\paragraph{Earliness weighting.}
Upweighting early-frame failure loss (weight $w_e$) is a tempting way to force earlier alarms, but
it asks the model to be confident before evidence exists. On the LIBERO-10 validation subset,
$w_e{=}0$ is best on all of AUC (0.996 vs.\ 0.986--0.991), bACC (0.986 vs.\ 0.959--0.975), and
constrained TWA (0.802 vs.\ 0.703--0.784 at bACC $\geq 0.95$, FPR $\leq 0.10$); large weights
($w_e \geq 2$) saturate $p_{\mathrm{fail}}$ near 1 from the first frame and inflate false alarms.
Earlier alarms are better obtained at the rule level (Table~\ref{tab:l10-operating-points}) than by
loss shaping.

\paragraph{Label refinement (latent onset).}
Outcome labels mark every frame of a failed rollout as positive, including frames before anything
went wrong. A one-round EM refinement that estimates a latent failure onset (median estimated onset
at 10\% of the rollout, mean 24\%) and re-trains on refined labels shifts alarms earlier at
permissive thresholds but does not improve validation AUC (0.973 vs.\ the teacher's 0.993). We
therefore keep plain outcome supervision for the main detector and report this as a negative
result on label semantics rather than architecture.

\section{Appendix B: Attention Maps Across All Layers}

\begin{figure*}[t]
\centering
\includegraphics[width=\textwidth]{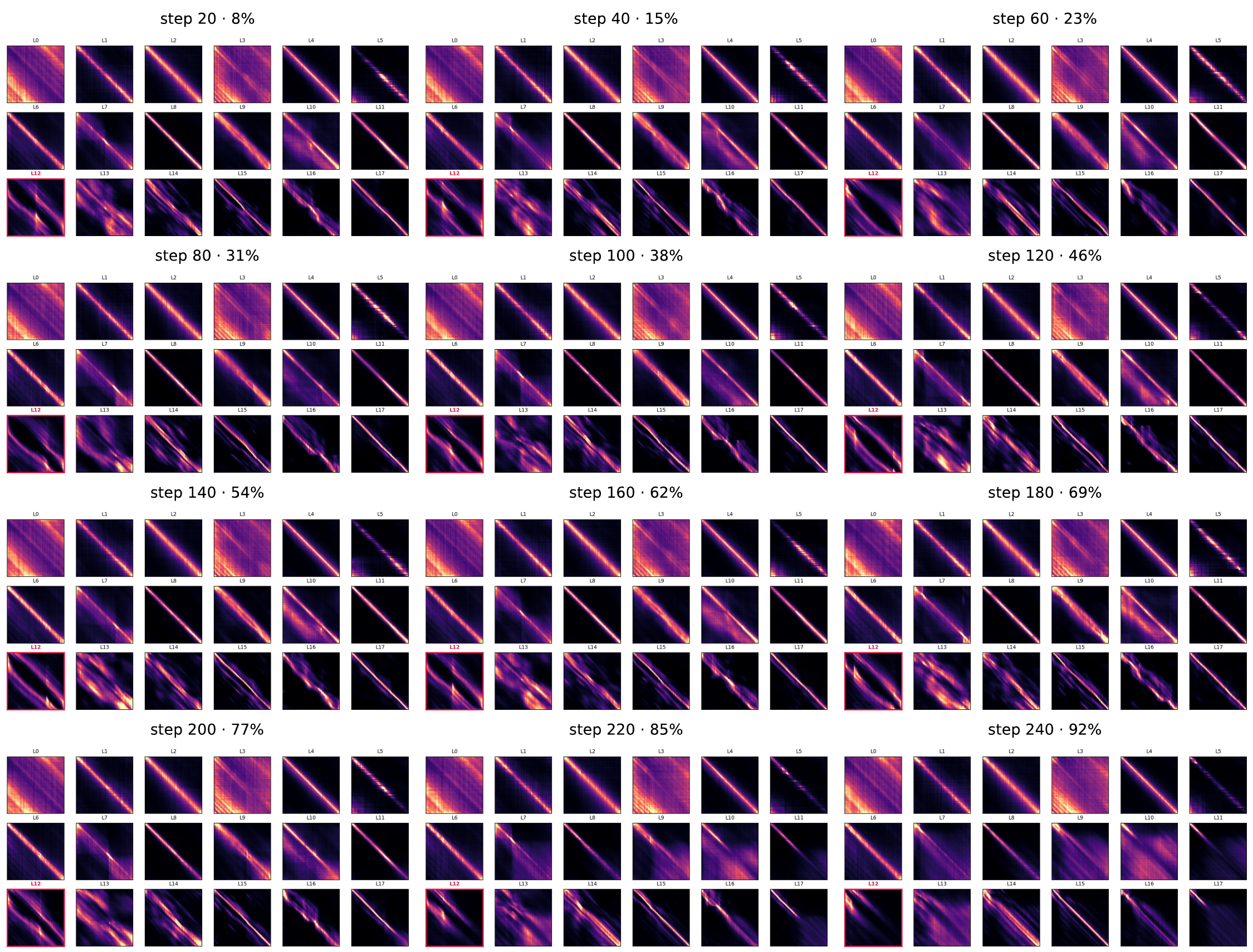}
\caption{Head-averaged action-to-action attention maps for all 18 action-expert layers, sampled
every 20 environment steps from the successful rollout in Figure~\ref{fig:attn-time}. Layer 12,
used by TRACE, is outlined in red.}
\label{fig:attn-layers}
\end{figure*}

Figure~\ref{fig:attn-layers} expands the layer-12 visualization of Figure~\ref{fig:attn-time} to
every layer of the action expert. Two regularities stand out. First, the layers are not
interchangeable: many early layers and
the final layer attend almost exclusively along the diagonal, i.e.\ each action token attends to
its temporal neighbors, and this pattern is nearly identical at every environment step. Such maps
carry little information about where the rollout stands within a manipulation phase. Second, the
mid-depth layers exhibit the progress-tracking dynamic described in the method section:
high-attention mass migrates across the map as a sub-goal nears completion and re-organizes when
the next phase begins, so consecutive replanning steps produce visibly different maps. Layer 12
shows this structure most consistently across the rollout, which is why the detector reads its
attention block; the layer-choice ablation (Table~\ref{tab:layer-ablation}) quantifies this,
showing that layers 6 and 17 are weaker detector inputs.

\section{Appendix C: Selected-Layer Attention on a Failing Rollout}

\begin{figure*}[t]
\centering
\includegraphics[width=0.88\textwidth]{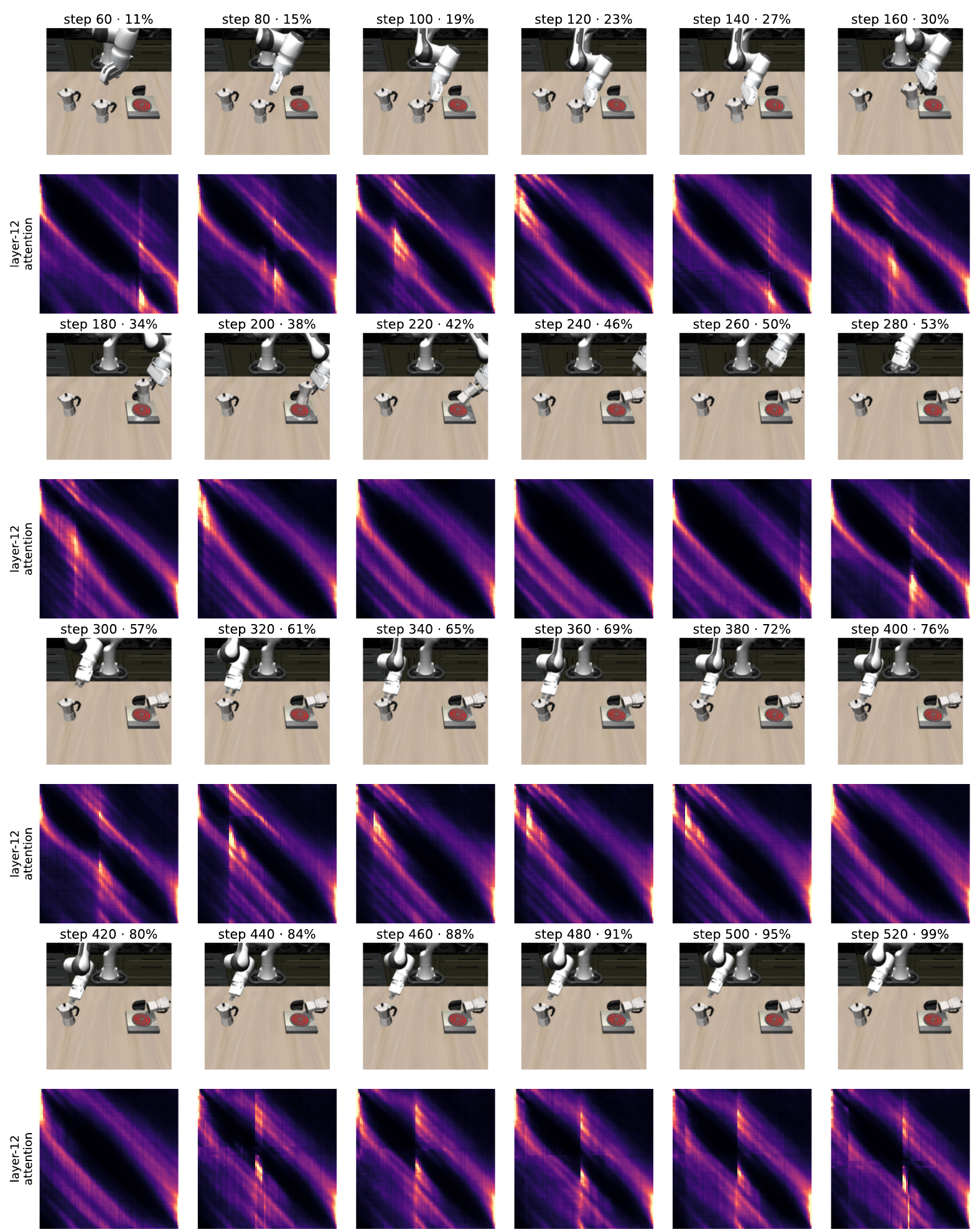}
\caption{Selected-layer action-to-action attention throughout a failing LIBERO-10 rollout,
sampled every 20 environment steps from step 60 to 520. Each column pairs a simulator frame
with its head-averaged map; all maps share a color scale.}
\label{fig:attn-time-failure}
\end{figure*}

Figure~\ref{fig:attn-time-failure} is the failure counterpart of Figure~\ref{fig:attn-time}. In
this episode the policy stalls while transferring the moka pots and never completes the second
placement; the rollout runs to the 520-step cap. The attention maps mirror this behavior. During
the first half the maps retain some of the ordered band structure seen on successful rollouts,
but the bands drift and re-form without the characteristic migration toward the earliest action
tokens that marks sub-goal completion. From roughly step 320 onward the structure decays further:
mass smears along broad diagonals, and discontinuous vertical seams appear where consecutive
action chunks disagree. The contrast between this disorder and the regular dynamic of
Figure~\ref{fig:attn-time} is precisely the temporal signature that the causal detector of the
method section learns to score.

\section{Appendix D: Robustness Across Alternative Task Splits}

To verify that the comparison of the main table is not specific to the canonical
held-out triple $\{0,3,9\}$, we repeat it on five additional frozen seen/unseen task
splits of LIBERO-10, registered before any detector was trained on them: new\_a--new\_e
hold out tasks $\{0,2,6\}$, $\{4,5,9\}$, $\{3,7,8\}$, $\{1,4,8\}$, and $\{2,5,7\}$
respectively, so that every LIBERO-10 task appears as an unseen task at least once.
All conventions match the main table and Appendix~A: identical training and calibration
protocol per method, operating thresholds selected on seen-task validation only and
transferred frozen to unseen tasks, and means over three training seeds. As in the main
table, the $\pi_{0.5}$ detector is trained on its own attention collection.
Tables~\ref{tab:appendix-splits-pi0} and~\ref{tab:appendix-splits-pi05} report the
full-sequence protocol of the main table. The TDQC rows use the corrected baseline
implementation with the original data splits and calibration protocol.
SAFE-MLP is listed for completeness but
excluded from the best/second-best marking: on our frozen rollouts its full-sequence
score degenerates to an episode-length cue (its median alarm occurs at $\approx$96\% of
the episode, i.e., at timeout, and its TWA stays near the $0.52$ floor), which inflates
AUC/bACC without detecting failures early. Table~\ref{tab:appendix-splits-safemlp-b}
therefore compares Ours and SAFE-MLP under the leak-resistant truncated protocol
(Appendix~A), which removes the length cue by truncating every episode to the shortest
rollout of its task.

\begin{table}[!t]
\centering
\footnotesize
\setlength{\tabcolsep}{1.5pt}
\renewcommand{\arraystretch}{0.94}
\begin{tabular}{lrrrrrr}
\toprule
& \multicolumn{3}{c}{Seen} & \multicolumn{3}{c}{Unseen} \\
\cmidrule(lr){2-4}\cmidrule(lr){5-7}
Method & AUC\up & bACC\up & TWA\up & AUC\up & bACC\up & TWA\up \\
\midrule
\multicolumn{7}{l}{\emph{Split new\_a (unseen tasks $\{0,2,6\}$, 28 unseen failures)}} \\
Ours & \underline{.992} & \underline{.972} & .754 & \underline{.909} & \textbf{.847} & \underline{.613} \\
SAFE-MLP & .995 & .986 & .562 & .967 & .927 & .536 \\
SAFE-LSTM & .988 & .956 & \textbf{.843} & .839 & .719 & .555 \\
TDQC LSTM-TD0 & \textbf{.999} & \textbf{.991} & .772 & \textbf{.931} & \underline{.843} & \textbf{.659} \\
TDQC MLP-TD0 & .965 & .911 & .787 & .736 & .631 & .503 \\
Mahalanobis & .952 & .909 & \underline{.810} & .708 & .541 & .467 \\
Cosine $k$-NN & .990 & .959 & .779 & .787 & .661 & .540 \\
FIPER & .866 & .815 & .589 & .856 & .703 & .521 \\
\midrule
\multicolumn{7}{l}{\emph{Split new\_b (unseen tasks $\{4,5,9\}$, 31 unseen failures)}} \\
Ours & .948 & .916 & .745 & .933 & \textbf{.870} & \textbf{.615} \\
SAFE-MLP & 1.000 & 1.000 & .519 & 1.000 & 1.000 & .519 \\
SAFE-LSTM & .973 & \textbf{.958} & .776 & .820 & .729 & .524 \\
TDQC LSTM-TD0 & \textbf{.986} & \underline{.956} & .732 & \textbf{.960} & \underline{.809} & \underline{.600} \\
TDQC MLP-TD0 & .950 & .918 & .795 & .803 & .610 & .460 \\
Mahalanobis & .955 & .904 & \textbf{.808} & \underline{.945} & .704 & .580 \\
Cosine $k$-NN & \underline{.979} & .933 & \underline{.802} & .824 & .722 & .555 \\
FIPER & .976 & .936 & .647 & .780 & .648 & .457 \\
\midrule
\multicolumn{7}{l}{\emph{Split new\_c (unseen tasks $\{3,7,8\}$, 38 unseen failures)}} \\
Ours & \textbf{.976} & \textbf{.950} & .661 & \textbf{.993} & \textbf{.956} & \textbf{.722} \\
SAFE-MLP & 1.000 & 1.000 & .519 & 1.000 & 1.000 & .519 \\
SAFE-LSTM & \textbf{.976} & \underline{.933} & \underline{.712} & .939 & .807 & .630 \\
TDQC LSTM-TD0 & .962 & .918 & .682 & \underline{.980} & .810 & .652 \\
TDQC MLP-TD0 & .865 & .879 & .671 & .946 & \underline{.852} & \underline{.700} \\
Mahalanobis & .895 & .850 & .623 & .921 & .725 & .605 \\
Cosine $k$-NN & \underline{.964} & .896 & \textbf{.716} & .949 & .705 & .626 \\
FIPER & .730 & .739 & .597 & .566 & .509 & .316 \\
\midrule
\multicolumn{7}{l}{\emph{Split new\_d (unseen tasks $\{1,4,8\}$, 45 unseen failures)}} \\
Ours & \textbf{.992} & \textbf{.978} & .678 & \textbf{.993} & \textbf{.950} & \underline{.717} \\
SAFE-MLP & 1.000 & 1.000 & .519 & 1.000 & 1.000 & .519 \\
SAFE-LSTM & .902 & .892 & .693 & .947 & .893 & .700 \\
TDQC LSTM-TD0 & .956 & \underline{.959} & \textbf{.730} & \underline{.982} & \underline{.929} & .699 \\
TDQC MLP-TD0 & .916 & .899 & .681 & .949 & .756 & .636 \\
Mahalanobis & .933 & .913 & \underline{.718} & .962 & .702 & .597 \\
Cosine $k$-NN & \underline{.973} & .943 & .707 & .918 & .817 & \textbf{.728} \\
FIPER & .941 & .892 & .684 & .679 & .692 & .520 \\
\midrule
\multicolumn{7}{l}{\emph{Split new\_e (unseen tasks $\{2,5,7\}$, 21 unseen failures)}} \\
Ours & \textbf{.993} & \textbf{.972} & \underline{.742} & \textbf{.991} & \textbf{.931} & \textbf{.701} \\
SAFE-MLP & 1.000 & 1.000 & .519 & 1.000 & 1.000 & .519 \\
SAFE-LSTM & \underline{.986} & \underline{.949} & \textbf{.762} & .906 & .753 & .568 \\
TDQC LSTM-TD0 & .979 & .934 & .727 & \underline{.989} & \underline{.854} & \underline{.681} \\
TDQC MLP-TD0 & .921 & .876 & .715 & .940 & .691 & .521 \\
Mahalanobis & .959 & .891 & .718 & .931 & .777 & .633 \\
Cosine $k$-NN & .956 & .917 & .716 & .937 & .832 & .660 \\
FIPER & .832 & .787 & .575 & .987 & .788 & .590 \\
\bottomrule
\end{tabular}
\caption{Failure detection with $\pi_0$ across five alternative LIBERO-10 task splits
(mean over three seeds; seen/unseen).}
\label{tab:appendix-splits-pi0}
\end{table}

\begin{table}[!t]
\centering
\footnotesize
\setlength{\tabcolsep}{1.5pt}
\renewcommand{\arraystretch}{0.94}
\begin{tabular}{lrrrrrr}
\toprule
& \multicolumn{3}{c}{Seen} & \multicolumn{3}{c}{Unseen} \\
\cmidrule(lr){2-4}\cmidrule(lr){5-7}
Method & AUC\up & bACC\up & TWA\up & AUC\up & bACC\up & TWA\up \\
\midrule
\multicolumn{7}{l}{\emph{Split new\_a (unseen tasks $\{0,2,6\}$, 60 unseen failures)}} \\
Ours & \textbf{.982} & \textbf{.959} & .628 & \textbf{.998} & \textbf{.985} & \textbf{.682} \\
SAFE-MLP & .965 & .896 & .703 & .940 & .840 & .578 \\
SAFE-LSTM & .723 & .761 & .647 & .565 & .506 & .468 \\
TDQC LSTM-TD0 & .959 & .913 & .735 & .917 & \underline{.861} & \underline{.638} \\
TDQC MLP-TD0 & \underline{.964} & \underline{.916} & \textbf{.779} & .820 & .769 & .619 \\
Mahalanobis & .905 & .821 & \underline{.757} & .875 & .625 & .536 \\
Cosine $k$-NN & .838 & .805 & .738 & .640 & .585 & .528 \\
FIPER & .772 & .739 & .567 & \underline{.957} & .704 & .520 \\
\midrule
\multicolumn{7}{l}{\emph{Split new\_b (unseen tasks $\{4,5,9\}$, 88 unseen failures)}} \\
Ours & \textbf{.982} & \textbf{.948} & .621 & \textbf{.970} & \textbf{.867} & .580 \\
SAFE-MLP & .936 & .906 & .624 & .971 & .917 & .636 \\
SAFE-LSTM & .829 & .780 & .674 & .643 & .641 & .583 \\
TDQC LSTM-TD0 & \underline{.954} & \underline{.944} & .658 & \underline{.916} & \underline{.829} & \textbf{.672} \\
TDQC MLP-TD0 & .929 & .896 & .680 & .884 & .813 & \underline{.629} \\
Mahalanobis & .923 & .873 & \textbf{.772} & .781 & .554 & .530 \\
Cosine $k$-NN & .842 & .790 & \underline{.694} & .569 & .523 & .478 \\
FIPER & .870 & .860 & .585 & .775 & .681 & .495 \\
\midrule
\multicolumn{7}{l}{\emph{Split new\_c (unseen tasks $\{3,7,8\}$, 156 unseen failures)}} \\
Ours & \textbf{.991} & \textbf{.982} & .677 & \textbf{.986} & \textbf{.930} & \underline{.619} \\
SAFE-MLP & .897 & .894 & .622 & .989 & .907 & .555 \\
SAFE-LSTM & .758 & .745 & .598 & .757 & .616 & .523 \\
TDQC LSTM-TD0 & \underline{.896} & \underline{.922} & .686 & \underline{.964} & \underline{.881} & .616 \\
TDQC MLP-TD0 & .869 & .857 & \textbf{.701} & \underline{.964} & .880 & \textbf{.628} \\
Mahalanobis & .859 & .834 & \underline{.694} & .931 & .500 & .500 \\
Cosine $k$-NN & .854 & .797 & .658 & .840 & .675 & .528 \\
FIPER & .862 & .838 & .627 & .550 & .509 & .300 \\
\midrule
\multicolumn{7}{l}{\emph{Split new\_d (unseen tasks $\{1,4,8\}$, 153 unseen failures)}} \\
Ours & \textbf{.992} & \textbf{.981} & .682 & \textbf{.968} & .849 & .570 \\
SAFE-MLP & .957 & .933 & .615 & .951 & .856 & .533 \\
SAFE-LSTM & .755 & .728 & .624 & .611 & .574 & .527 \\
TDQC LSTM-TD0 & \underline{.947} & \underline{.932} & \textbf{.721} & .962 & \underline{.897} & \underline{.624} \\
TDQC MLP-TD0 & .914 & .886 & \underline{.718} & \underline{.964} & \textbf{.901} & \textbf{.650} \\
Mahalanobis & .870 & .823 & .697 & .952 & .535 & .512 \\
Cosine $k$-NN & .886 & .831 & .640 & .818 & .681 & .531 \\
FIPER & .908 & .865 & .683 & .750 & .612 & .363 \\
\midrule
\multicolumn{7}{l}{\emph{Split new\_e (unseen tasks $\{2,5,7\}$, 106 unseen failures)}} \\
Ours & \textbf{.979} & \textbf{.953} & .637 & \textbf{.976} & \textbf{.939} & \underline{.665} \\
SAFE-MLP & .922 & .894 & .669 & 1.000 & .983 & .697 \\
SAFE-LSTM & .828 & .810 & .714 & .670 & .593 & .532 \\
TDQC LSTM-TD0 & \underline{.891} & \underline{.888} & .704 & .949 & \underline{.851} & \textbf{.669} \\
TDQC MLP-TD0 & .886 & .856 & .716 & \underline{.955} & .824 & .657 \\
Mahalanobis & .851 & .848 & \textbf{.757} & .716 & .634 & .529 \\
Cosine $k$-NN & .843 & .812 & \underline{.721} & .716 & .656 & .622 \\
FIPER & .810 & .772 & .576 & .782 & .661 & .467 \\
\bottomrule
\end{tabular}
\caption{Failure detection with $\pi_{0.5}$ across five alternative LIBERO-10 task splits
(mean over three seeds; seen/unseen).}
\label{tab:appendix-splits-pi05}
\end{table}

\begin{table}[!t]
\centering
\footnotesize
\setlength{\tabcolsep}{0.9pt}
\renewcommand{\arraystretch}{0.94}
\begin{tabular}{lrrrrrr}
\toprule
& \multicolumn{3}{c}{Seen} & \multicolumn{3}{c}{Unseen} \\
\cmidrule(lr){2-4}\cmidrule(lr){5-7}
Split / Method & AUC\up & bACC\up & TWA\up & AUC\up & bACC\up & TWA\up \\
\midrule
\multicolumn{7}{l}{\emph{$\pi_0$ policy}} \\
new\_a -- Ours & \textbf{.870} & \textbf{.826} & \textbf{.758} & \textbf{.618} & .520 & .461 \\
\phantom{new\_a} -- SAFE-MLP & .803 & .781 & .556 & .591 & \textbf{.559} & \textbf{.486} \\
new\_b -- Ours & \textbf{.845} & \textbf{.804} & \textbf{.674} & \textbf{.615} & \textbf{.571} & \textbf{.515} \\
\phantom{new\_b} -- SAFE-MLP & .720 & .777 & .537 & .601 & .500 & .500 \\
new\_c -- Ours & \textbf{.684} & \textbf{.705} & \textbf{.545} & \textbf{.960} & \textbf{.831} & \textbf{.647} \\
\phantom{new\_c} -- SAFE-MLP & .569 & .586 & .278 & .915 & .629 & .372 \\
new\_d -- Ours & \textbf{.720} & \textbf{.717} & \textbf{.564} & \textbf{.892} & \textbf{.829} & \textbf{.663} \\
\phantom{new\_d} -- SAFE-MLP & .526 & .602 & .426 & .795 & .813 & .580 \\
new\_e -- Ours & \textbf{.862} & \textbf{.822} & \textbf{.716} & \textbf{.816} & \textbf{.647} & \textbf{.544} \\
\phantom{new\_e} -- SAFE-MLP & .753 & .765 & .552 & .450 & .500 & .500 \\
\midrule
\multicolumn{7}{l}{\emph{$\pi_{0.5}$ policy}} \\
new\_a -- Ours & .824 & .749 & .651 & \textbf{.768} & \textbf{.633} & \textbf{.453} \\
\phantom{new\_a} -- SAFE-MLP & \textbf{.869} & \textbf{.821} & \textbf{.653} & .649 & .558 & .286 \\
new\_b -- Ours & \textbf{.858} & \textbf{.831} & \textbf{.597} & .472 & .489 & \textbf{.480} \\
\phantom{new\_b} -- SAFE-MLP & .820 & .768 & .569 & \textbf{.615} & \textbf{.521} & .247 \\
new\_c -- Ours & \textbf{.797} & \textbf{.768} & \textbf{.699} & .926 & \textbf{.805} & .508 \\
\phantom{new\_c} -- SAFE-MLP & .643 & .687 & .413 & \textbf{.928} & .778 & \textbf{.559} \\
new\_d -- Ours & \textbf{.755} & .716 & \textbf{.619} & \textbf{.887} & .783 & .468 \\
\phantom{new\_d} -- SAFE-MLP & .722 & \textbf{.736} & .409 & .885 & \textbf{.850} & \textbf{.661} \\
new\_e -- Ours & \textbf{.899} & \textbf{.859} & .636 & .723 & .544 & \textbf{.500} \\
\phantom{new\_e} -- SAFE-MLP & .830 & .793 & \textbf{.653} & \textbf{.737} & \textbf{.703} & .413 \\
\bottomrule
\end{tabular}
\caption{TRACE and SAFE-MLP under the leak-resistant task-minimum truncated protocol across
five alternative LIBERO-10 task splits.}
\label{tab:appendix-splits-safemlp-b}
\end{table}

\FloatBarrier

\begin{figure*}[t]
\centering
\includegraphics[width=\textwidth]{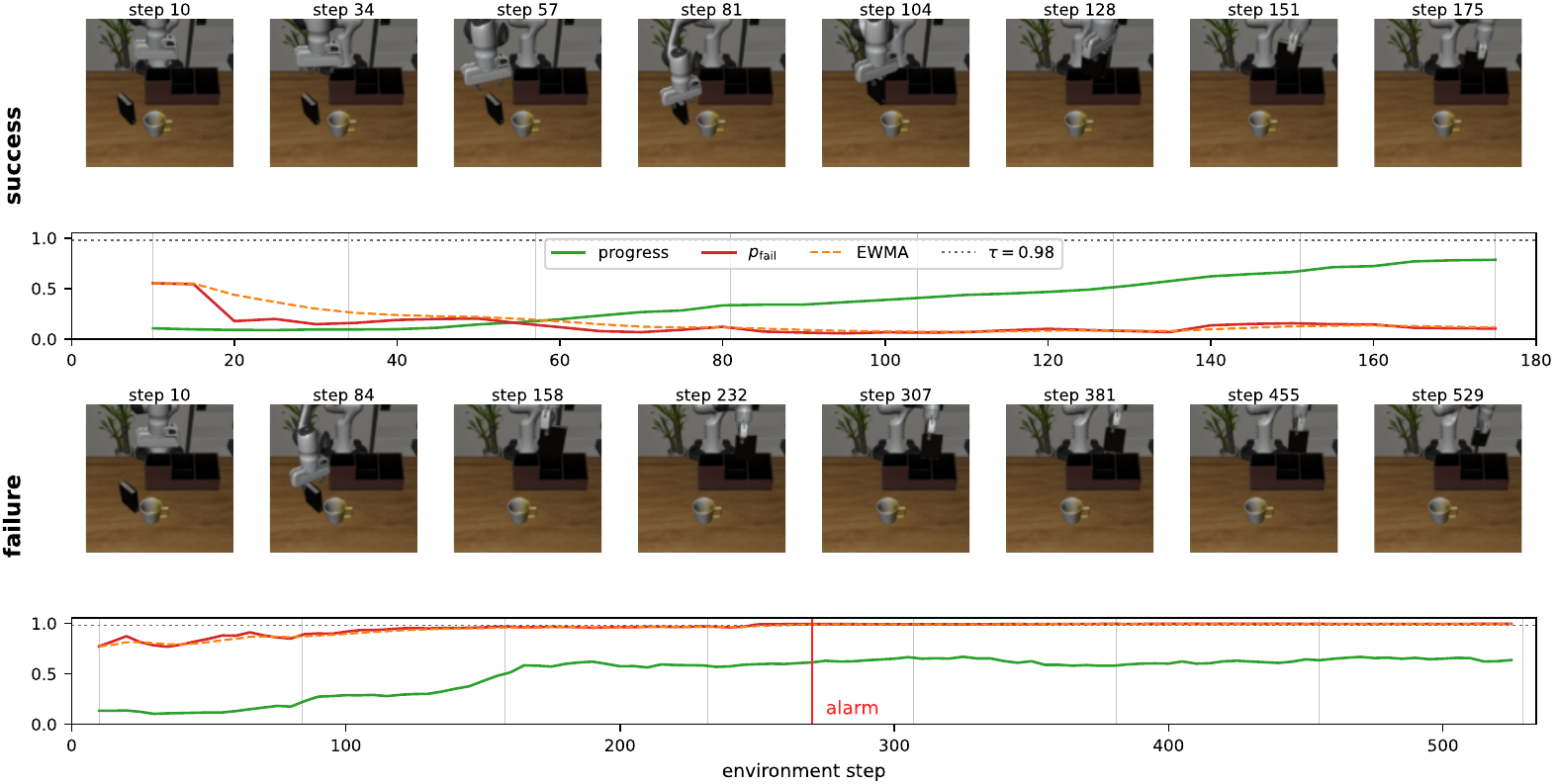}
\caption{Complete version of Figure~\ref{fig:detector-online} with successful (top) and failing
(bottom) rollouts and eight evenly sampled frames per rollout. Curves show predicted progress,
failure score, and its EWMA; the red vertical line marks the alarm.}
\label{fig:detector-online-full}
\end{figure*}

\end{document}